\documentclass{article}
\usepackage[T1]{fontenc}
\usepackage{graphicx,booktabs,amsmath,amssymb,microtype}
\usepackage{hyperref}
\expandafter\def\expandafter\UrlBreaks\expandafter{\UrlBreaks\do\/\do\-\do\.}

\usepackage[preprint]{icml2027}
\usepackage{amsthm}
\newtheorem{proposition}{Proposition}
\newcommand{\PaperTitle}{Writing Features, Struggling to Classify: Inside Zero-Shot Weight-Space Programming}
\newcommand{\Acc}{\operatorname{Acc}}
\newcommand{\R}{\mathbb{R}}
\newcommand{\tok}{\texttt{o200k\_base}}
\newcommand{\arx}[1]{\href{https://arxiv.org/abs/#1}{arXiv:#1}}
\icmltitlerunning{Writing Features, Struggling to Classify}
\hypersetup{pdftitle={\PaperTitle},pdfauthor={Yoshihiro Yamada},pdfsubject={Preprint},hidelinks}
\begin{document}
\twocolumn[
\icmltitle{Writing Features, Struggling to Classify:\\ Inside Zero-Shot Weight-Space Programming}
\begin{icmlauthorlist}
\icmlauthor{Yoshihiro Yamada}{pfn}
\end{icmlauthorlist}
\icmlaffiliation{pfn}{Preferred Networks, Inc., Tokyo, Japan}
\icmlcorrespondingauthor{Yoshihiro Yamada}{yyamada@preferred.jp}
\icmlkeywords{Weight-space programming, neural network parameter generation, representation analysis}
\vskip 0.16in
]
\printAffiliationsAndNotice{}

\begin{abstract}
Can a language model build an image classifier solely by writing its numerical weights as text, without training data, code execution, or feedback? Listing every weight in text severely limits network size, keeping modern architectures out of reach. Even in compact fully connected and wide Kronecker-factored classifiers within this length limit, GPT-6.3 Astra trails supervised training across four vision benchmarks. Output length does not explain this gap: for every classifier Astra completes, a more accurate trained network fits inside the tokens spent. Layer-wise analysis instead reveals a split between writing early features and calibrating the final layer. In narrow fully connected networks, frozen first layers form interpretable, task-specific filters that consistently beat random weights and layers written for other tasks. Asking Astra to rewrite the final layer on its frozen features fails to raise mean accuracy, whereas fitting that layer with labels yields large gains. In wide Kronecker networks, label-fitted final layers boost accuracy even when random projections beat Astra's features. Large gains from refitting a head on frozen weights can thus misdiagnose feature quality.
\end{abstract}

\section{Introduction}\label{sec:intro}

A language model can describe the horizontal bar and descending stroke of a handwritten seven, yet turning that verbal intuition into weights requires specifying how pixels combine and how classes compete. In \emph{weight-space programming} (WSP), a language model reads, edits, or writes another network's parameters directly \citep{takehi,goworek}. To test this capability at its most elementary level without offloading work to code execution or trial-and-error feedback, we study a strict explicit-list zero-shot setting: given only a symbolic task and architecture specification, the generator must list every quantized weight as text without training images or tools. On digit and medical imaging tasks, some zero-shot classifiers beat chance yet still trail supervised baselines \citep{goworek,gravinghoff,lindholz}.

\begin{figure*}[t]
\centering
\includegraphics[width=\textwidth]{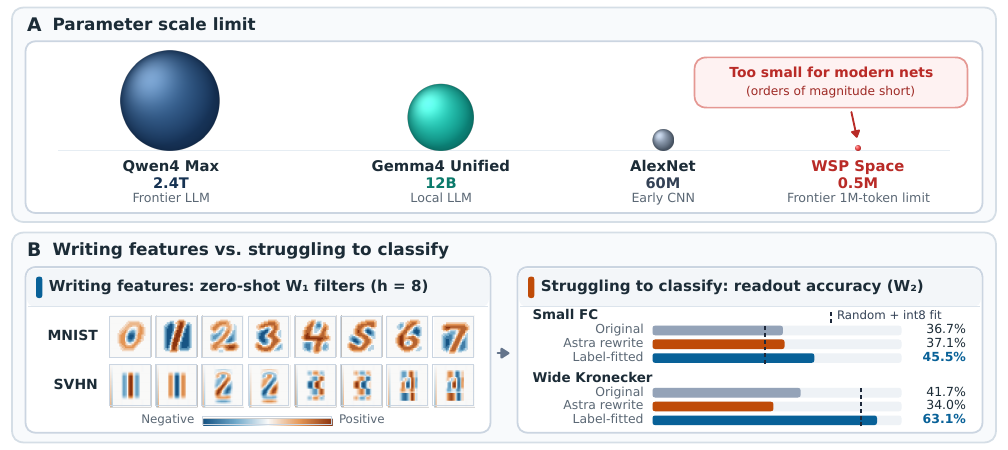}
\caption{\textbf{Scale limit and layer-wise dissociation in zero-shot weight-space programming.} \textbf{(A)} Explicit $1\text{M}$-token weight lists cap near $0.5\text{M}$ integers, orders of magnitude below AlexNet \citep{alexnet}, Gemma4~Unified \citep{gemma4}, and Qwen4~Max \citep{qwen4max} (schematic sphere sizes). \textbf{(B)} Left: decoded width-eight first-layer filters ($W_1$) trace digits on MNIST and contrast-paired centered digits on SVHN. Right: on frozen generated features, fresh Astra readout rewrites ($W_2$) stall in dense models and drop in Kronecker models, whereas label-fitted readouts improve both (dashed ticks: fits on random features; Appendix~\ref{app:samplecurve}, Figure~\ref{fig:recovery}).}
\label{fig:concept}
\end{figure*}

Two distinct mechanisms could explain this accuracy gap: text descriptions might simply lack room to express an accurate network, or accurate solutions might fit easily while the generator fails to compose effective weights. At modern network scales, explicit text notation is indeed a hard barrier, placing standard convolutional and transformer models orders of magnitude beyond frontier context windows (Figure~\ref{fig:concept}A). Below this scale ceiling, however, compact dense and Kronecker-factored classifiers remain small enough to write in full, allowing us to test directly whether token budgets or weight synthesis limit zero-shot performance. Across four vision benchmarks, we find that every classifier GPT-6.3 Astra completes already expends enough tokens on every turn to hold a substantially more accurate trained network of the same architecture.

If token room is not the binding constraint on completed runs, where inside the generated network does synthesis break down? Inspecting decoded narrow layers reveals recognizable digit and garment templates even when the full classifier misclassifies most test images (Figure~\ref{fig:concept}B, left). Separating feature extraction from classification through frozen-layer linear probes \citep{alain} and readout interventions exposes a clear layer-wise asymmetry. Early narrow layers capture task-tailored visual structure that outperforms untrained noise and cross-task transfer while rivaling supervised layers trained on small labeled subsets, whereas standalone zero-shot rewrites of the final classification head stall even when the frozen first-layer weights are disclosed verbatim (Figure~\ref{fig:concept}B, right). Meanwhile, in wide compressed layers where untrained random projections already form strong bases, supervised head refitting produces large accuracy jumps even when generated features trail random weights, showing that post-fit accuracy gains alone cannot establish feature quality.

Our contributions are threefold:
\begin{itemize}
\setlength{\itemsep}{1pt}\setlength{\parskip}{0pt}\setlength{\topsep}{2pt}
\item \textbf{Capacity bounds vs.\ constructive feasibility.} We prove that explicit $1\text{M}$-token \tok{} decimal lists hold at most $0.5\text{M}$ integers (roughly one $707\times 707$ matrix) and verify constructively across $384$ generations ($234$ complete classifiers) that more accurate trained references fit turn by turn inside Astra's emitted token counts (Sections~\ref{sec:bounds} and~\ref{sec:e2e}).
\item \textbf{Controlled zero-shot feature probes.} Probing all $192$ multi-turn first layers against matched Gaussian draws, cross-task transfer, and $10$--$10{,}000$-image supervised learning curves (plus spatial-smoothing, permutation, and bias controls), we show that generated features beat random and partner-task baselines across all four narrow dense settings and two RGB Kronecker settings ($6/8$ family-benchmark panels; Sections~\ref{sec:controls} and~\ref{sec:samplecurve}).
\item \textbf{Readout bottleneck and diagnostic pitfall.} Comparing fresh zero-shot readout rewrites against format-matched int8 supervised fits on identical frozen layers, we show that readout rewriting stalls ($+0.45$ points dense, $-7.65$ Kronecker) where label fitting gains $+8.83$ and $+21.47$ points, including $67$ wide Kronecker runs with below-random probe accuracy (Sections~\ref{sec:readout} and~\ref{sec:discussion}).
\end{itemize}

\section{Related Work}\label{sec:related}

\paragraph{Supervision and interfaces in WSP.}
Early WSP studies compiled control policies into weights and edited small networks \citep{takehi}, while WeightBench evaluated tasks including weight reading, repair, synthesis, and data-free compression \citep{weightbench}. On MNIST, some zero-shot classifiers beat chance while trailing supervised baselines \citep{goworek,gravinghoff}, and a similar test-AUC gap holds across six MedMNIST tasks even against $256$-image training \citep{lindholz}; \citet{goworek} also inspect first-layer stroke and region detectors and test classifiers for rotated digits. Other interfaces relax zero-shot constraints via validation recalls and confusion matrices \citep{gravinghoff}, checkpoint repair \citep{repair}, closed-form classifier code over labeled embeddings \citep{uddin}, or forward-only head edits using cached activations and labels \citep{rvwsp}. Two recent studies probe generated representations more directly: \citet{hindi} test restricted-Python weight generation on chest radiographs across zero-shot CNNs without dataset names, feedback-assisted variants with practice scores or channel summaries, and heads on a pretrained ResNet-50, while \citet{civitarese} freezes encoders built by LLM-written Python code for wearable human activity recognition and compares them against matched random encoders under linear and nonlinear probes across downstream label budgets. In contrast, we require explicit integer weight lists for complete two-layer image classifiers without code execution, check turn-by-turn reference fit within emitted lengths, calibrate Stage-1 feature learning against full-label probes, and freeze each decoded first layer verbatim to compare its original readout against both a fresh zero-shot rewrite and a format-matched supervised fit.

\paragraph{Compact descriptions and representation probes.}
Hypernetworks generate weights from learned embeddings \citep{hyper}, recent generators predict updates, weight subsets, or adapters across task or checkpoint corpora \citep{gpt,pdiff,text2lora}, and \citet{knyazev} pretrain Theta to reconstruct weights and compare latent optimization with an LLM-written CNN. Other compact representations fit mixing weights or latents over seeded bases or frozen mappings using training data \citep{pranc,mapping,kilobyte}. We use sums of Kronecker products \citep{zhouwu,zhou,phm,compacter}, a factorization related to LoKr adapters \citep{lokr}; deterministic expansion lets us vary description length at width $1{,}024$ while evaluating trained and generated models through one decoder. Linear probes quantify linearly accessible class information in frozen layers \citep{alain}, while cross-task feature transfer tests task specificity \citep{yosinski}. Because wide random nonlinear layers already support strong linear classifiers \citep{elm,saxe}, pairing common probes with width-matched Gaussian draws and cross-task transfer controls (alongside spatial-smoothing checks) is essential to isolate target-tailored filter design.

\section{Token-Capacity Limits and Feasibility}\label{sec:bounds}

When a zero-shot weight generator scores poorly, two possibilities must be separated: the text budget might be too short to describe any accurate model, or an accurate model might fit easily while the generator fails to write suitable weights. Separating them requires asking how many independent weights an explicit text list can represent in general, and how many tokens suffice to write \emph{one} accurate classifier for a specific task.

\subsection{Capacity of an explicit weight list}\label{sec:scale}

Fix an architecture and deterministic decoder $D$, and let $C$ count visible token positions available for weights (treating the full context window as $C$ gives an optimistic ceiling, since prompts and reasoning share context).

\begin{proposition}\label{prop:info}
For vocabulary size $V$, fixed-length messages of $C$ tokens can cover all assignments of $P$ independent $b$-bit entries only if
\begin{equation}
 bP\le C\log_2 V .
 \label{eq:bits}
\end{equation}
\end{proposition}
\begin{proof}
At most $V^C$ inputs map to $2^{bP}$ assignments, so $bP\le C\log_2 V$. Allowing shorter messages adds under one bit for $V\ge 2$, since $\sum_{i=0}^C V^i < 2V^C$.
\end{proof}

At $C=1\text{M}$ tokens and $V=200{,}000$, Eq.~\eqref{eq:bits} permits at most $2.20\text{M}$ independent 8-bit entries even under optimal bit packing. Human-readable decimal notation under \tok{} \citep{tiktoken} imposes a tighter syntactic floor.

\begin{proposition}\label{prop:decimal}
Under \tok{}, an explicit list of $P\geq 1$ ASCII decimal integers separated by commas or line breaks, with optional minus signs, uses at least $2P-1$ tokens, so
\begin{equation}
 P\leq\left\lfloor(C+1)/2\right\rfloor .
 \label{eq:csv}
\end{equation}
\end{proposition}
\begin{proof}
\tok{} isolates ASCII digit runs from punctuation and line breaks before byte-pair merging. Each entry consumes at least one digit token and each of the $P-1$ gaps consumes at least one delimiter token, even when a minus sign merges with a comma; headers and scale lines only add overhead.
\end{proof}

A $1\text{M}$-token visible list can therefore hold at most $0.5\text{M}$ integers, roughly a single $707\times 707$ matrix (Figure~\ref{fig:concept}A), orders of magnitude below AlexNet ($60\text{M}$; \citealp{alexnet}), Gemma4~Unified ($12\text{B}$; \citealp{gemma4}), and Qwen4~Max ($2.4\text{T}$; \citealp{qwen4max}).

\subsection{A constructive length test for a target task}

Whereas Propositions~\ref{prop:info} and~\ref{prop:decimal} bound arbitrary weight arrays, a single high-accuracy network settles feasibility for a target task. Over complete explicit-list messages $\mathcal S$ accepted by $D$, define the shortest length achieving accuracy $a$ as
\begin{equation}
 L^\star(a)=\min_{s\in\mathcal S\,:\,\Acc(D(s))\ge a}\ell(s),
 \label{eq:minimum}
\end{equation}
with $\min\varnothing=\infty$. Any trained reference $s_{\rm ref}\in\mathcal S$ with decoded accuracy $a_{\rm ref}$ brackets $L^\star(a_{\rm ref})$ alongside Eq.~\eqref{eq:csv}:
\begin{equation}
 2P-1\le L^\star(a_{\rm ref})\le\ell(s_{\rm ref}).
 \label{eq:sandwich}
\end{equation}
For a generated submission with comment-excluded visible token counts $b_t$ on each turn $t$, serializing the trained weights in the identical row schedule with lossless compact spacing yields turn strings $s_{\rm ref}^{(t)}$. Checking
\begin{equation}
 \ell(s_{\rm ref}^{(t)})\le b_t
 \quad\text{for every turn }t
 \label{eq:fits}
\end{equation}
proves constructively that accuracy $a_{\rm ref}$ is expressible within the comment-excluded token length Astra actually emitted on every turn.

\section{Experimental Design}\label{sec:methods}

Section~\ref{sec:bounds} showed that explicit decimal lists restrict full networks to compact parameter counts while offering a turn-by-turn test of whether accurate weights fit within emitted lengths. To separate description-length limits from weight-synthesis capability, we compare two parameterizations: small fully connected networks whose token cost grows linearly with width, and wide Kronecker-factored networks that express $1{,}024$-unit layers within compact descriptions.

\subsection{Benchmarks and two-layer parameterizations}

We evaluate MNIST \citep{lecun}, Fashion-MNIST \citep{fashion}, cropped SVHN \citep{svhn}, and CIFAR-10 \citep{cifar} on official train and test splits under channel normalization without augmentation (excluding the SVHN extra split; Appendix~\ref{app:protocol}). Flattening an input image to $x\in\R^d$ ($d=784$ grayscale, $3{,}072$ RGB), every network predicts $\arg\max f(x)$ from
\begin{equation}
 H(x)=\mathrm{ReLU}(W_1x+b_1),\quad f(x)=W_2 H(x)+b_2.
 \label{eq:mlp}
\end{equation}
\textbf{Small fully connected (dense) networks} list every weight explicitly across widths $h\in\{2,4,8,16,32\}$, using $(d+11)h+10$ integers. \textbf{Wide compressed (Kronecker) networks} arrange $1{,}024$ hidden units as a $32\times 32$ grid and write
\begin{align}
 W_1 &= \sum_{i=1}^{K_1} A_i\otimes B_i, &
 b_1 &= \sum_{j=1}^{2} u_j\otimes v_j, \nonumber\\
 W_2 &= \sum_{i=1}^{K_2} F_i\otimes G_i ,
 \label{eq:kron}
\end{align}
where $\otimes$ denotes the Kronecker product ($A_i\in\R^{32\times r}$ and $B_i\in\R^{32\times c}$ expand to $1{,}024\times rc$ over $r\times c$ inputs, $28\times 28$ grayscale or $96\times 32$ stacked RGB, with $u_j,v_j\in\R^{32}$, $F_i\in\R^{2\times 32}$, $G_i\in\R^{5\times 32}$, and dense $b_2\in\R^{10}$; Appendix~\ref{app:protocol}), requiring $32(r+c)K_1+224K_2+138$ integers. Whereas an explicit width-$1{,}024$ dense classifier would require $1.63\text{M}$ decimal tokens on MNIST and $6.32\text{M}$ on CIFAR-10, we test seven factor pairs $(K_1,K_2)$ from $(1,1)$ to $(16,8)$; the largest tested pair below $128{,}000$ standard tokens compresses trained $1{,}024$-unit models by $24.1\times$ to $79.0\times$ within $1.55$ points of dense accuracy (Appendix~\ref{app:sweepoverview}, Table~\ref{tab:width}). Because families vary width and structure together, primary controls compare layers \emph{within} each architecture.

\subsection{Schedules, prompting, and scoring}\label{sec:design}

Across all four benchmarks and $12$ architectures ($20$ dense and $28$ Kronecker configurations; $48$ configurations total), we collected four fresh single-response and four fresh multi-turn submissions ($384$ classifiers) from GPT-6.3 Astra at medium reasoning effort (design history in Appendix~\ref{app:protocol}). Multi-turn conversations partition tensor rows across two to eight turns without intermediate feedback; because schedules also differ in instructions and token caps, we compare them as complete procedures.

Prompts specify dataset names, class order, pixel layout, normalization, equations, shapes, and syntax without images, tools, or code execution. Each tensor specifies a positive scale $s$ and integers $q\in[-127,127]$ decoded as $sq$ (entries outside $[-127,127]$ are clipped under both primary and strict parsers); references are trained for 20 epochs with AdamW \citep{adamw} and quantized identically. A submission is \emph{complete} if all required rows have exact length and all scales are positive prior to zero-padding repair. All $384$ attempts are scored, Eq.~\eqref{eq:fits} is checked on complete submissions, and all $192$ multi-turn runs enter the layer analyses in Sections~\ref{sec:probe_design} and~\ref{sec:readout_design} to keep architecture frequencies balanced (strict-parsing and complete-only checks appear in Appendices~\ref{app:parser} and~\ref{app:variation}).

\begin{table}[t]
\centering
\caption{\textbf{First-layer feature conditions under the common linear probe.} \emph{Labels} lists training images for $(W_1,b_1)$ / $(W_2,b_2)$. \emph{Ridge} fits an unconstrained float64 probe on standardized post-ReLU activations using all training labels (\emph{Full}). \emph{Random} uses $50$ matched Gaussian draws ($\Delta_P$: \emph{Astra} minus \emph{Random}, pp); \emph{Other task} transfers same-round layers across MNIST $\leftrightarrow$ Fashion-MNIST or SVHN $\leftrightarrow$ CIFAR-10; \emph{Supervised} trains $20$-epoch AdamW on stratified nested subsets ($5$ reps).}
\label{tab:probe_conditions}
\footnotesize\setlength{\tabcolsep}{4.2pt}
\begin{tabular}{@{}llll@{}}
\toprule
Condition & First layer & Readout & Labels\\
\midrule
Astra & Astra (original) & Ridge & $0$ / Full\\
Random & Gaussian & Ridge & $0$ / Full\\
Other task & Astra (other task) & Ridge & $0$ / Full\\
Supervised & Trained & Ridge & $10$--$10\text{k}$ / Full\\
\bottomrule
\end{tabular}
\end{table}

\begin{figure*}[t]
\centering
\includegraphics[width=\textwidth]{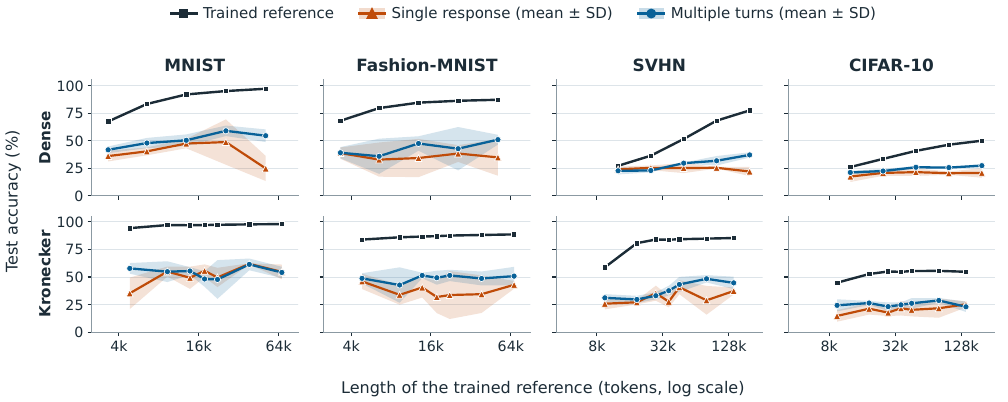}
\caption{\textbf{End-to-end test accuracy across architectures and reference token lengths.} Curves connect architectures within each family by standard reference length, plotting four-generation means $\pm 1$ sample SD across all attempts including zero-filled incomplete runs (completion counts in Table~\ref{tab:gaps}; separate log horizontal ranges for grayscale and RGB). \emph{Trained references} climb with dense width and remain accurate across compact Kronecker factorizations. Schedule differences vary even at short lengths where both complete, while \emph{single-response} accuracy plateaus or drops on longer descriptions as outputs omit rows or miscount entries and \emph{multi-turn} runs remain far below supervised training across all four benchmarks (Section~\ref{sec:e2e}).}
\label{fig:overview}
\end{figure*}

\subsection{Evaluating first-layer features}\label{sec:probe_design}

To test whether Astra writes useful visual features even when full classifiers underperform, we apply a common linear probe across all $192$ multi-turn first layers against the three baselines in Table~\ref{tab:probe_conditions} (ridge penalty $\lambda$ selected on a stratified $10\%$ validation split before full-data refitting; supplementary spatial-smoothing, pixel-permutation, and bias-equalized checks appear in Appendices~\ref{app:sweepoverview} and~\ref{app:probe}). If Astra encodes target-specific visual structure rather than generic projections, its features should exceed both \emph{Random} ($\Delta_P>0$) and \emph{Other task} baselines and match \emph{Supervised} layers trained on a nontrivial labeled budget.

\begin{table}[!t]
\centering
\caption{\textbf{Readout conditions in the prescribed int8 format.} \emph{Labels} lists training images for $(W_1,b_1)$ / $(W_2,b_2)$. \emph{Astra (fresh call)} prompts a new single-turn call with frozen $(W_1,b_1)$ disclosed verbatim; \emph{Ridge} fits the prescribed int8 ridge objective (closed-form for dense, rank-$K_2$ alternating least squares with shared-scale quantization for Kronecker; Appendix~\ref{app:probe}), averaged over $50$ Gaussian draws for \emph{Random + fit}.}
\label{tab:readout_conditions}
\footnotesize\setlength{\tabcolsep}{4.2pt}
\begin{tabular}{@{}llll@{}}
\toprule
Condition & First layer & Readout & Labels\\
\midrule
Original & Astra (original) & Astra (original) & $0$ / $0$\\
Fresh rewrite & Astra (original) & Astra (fresh call) & $0$ / $0$\\
Label-fitted & Astra (original) & Ridge & $0$ / Full\\
Random + fit & Gaussian & Ridge & $0$ / Full\\
\bottomrule
\end{tabular}
\end{table}

\subsection{Evaluating readout composition}\label{sec:readout_design}

Linear probes measure information linearly accessible in $(W_1,b_1)$, not whether Astra itself can compose a classifier from those features. Across all $192$ multi-turn networks, we freeze each decoded first layer verbatim and compare the prescribed-format readout conditions in Table~\ref{tab:readout_conditions} (selecting ridge penalties $\lambda$ on the same $10\%$ validation split and weighting configurations equally within each family after averaging the four rounds). If end-to-end deficits merely reflect multi-turn drift while writing both layers together, \emph{Fresh rewrite} should improve over \emph{Original} toward \emph{Label-fitted}; if readout composition itself is a bottleneck, \emph{Fresh rewrite} should stall far below \emph{Label-fitted}.

\section{Results}\label{sec:results}

\subsection{Multi-turn completion within token budgets}\label{sec:e2e}

Single-response generation hits an effective reliability ceiling near $25.7\text{K}$ reference tokens, roughly one-fifth of the $128\text{K}$ single-response output cap: Astra completed $80$ of $104$ attempts across the $26$ configurations up to $25.7\text{K}$ tokens, versus only $2$ of $88$ across the $22$ longer configurations (peaking at $38{,}554$ visible tokens; Figure~\ref{fig:overview}). These failures were not output-cap truncations, as all $968$ archived responses finished below their configured caps and $109$ of $110$ incomplete single responses still emitted \texttt{END} after omitting rows or miscounting entries (Appendix~\ref{app:lengths}, Table~\ref{tab:incomplete}). Partitioning tensors across two to eight turns mitigated this per-turn limit, lifting overall completion from $42.7\%$ ($82/192$) to $79.2\%$ ($152/192$, reaching $197{,}879$ visible tokens and completing at least once in all $48$ configurations; Table~\ref{tab:gaps}), although $40$ multi-turn runs still miscounted entries in at least one row despite emitting every row index and \texttt{END}. Because only multi-turn generation spans all $48$ configurations reliably, we focus the layer-wise analyses in Sections~\ref{sec:controls}--\ref{sec:readout} on the multi-turn classifiers.

\begin{table}[t]
\centering
\caption{\textbf{Completion counts and accuracy deficits.} Complete submissions out of $48$ attempts per dataset ($192$ total) under each schedule, plus median and minimum accuracy shortfalls (pp) versus trained references across complete runs.}
\label{tab:gaps}
\small\setlength{\tabcolsep}{4pt}
\begin{tabular}{@{}lrrrr@{}}
\toprule
&\multicolumn{2}{c}{Complete}&\multicolumn{2}{c}{Deficit (pp)}\\
\cmidrule(lr){2-3}\cmidrule(l){4-5}
Dataset & Single & Multi & Median & Min.\\
\midrule
MNIST & 28/48 & 41/48 & 40.10 & 23.28\\
Fashion-MNIST & 33/48 & 41/48 & 36.98 & 23.73\\
SVHN & 11/48 & 36/48 & 31.42 & 0.60\\
CIFAR-10 & 10/48 & 34/48 & 19.63 & 3.29\\
\midrule
All & 82/192 & 152/192 & 35.79 & 0.60\\
\bottomrule
\end{tabular}
\end{table}

Even where multi-turn scheduling improved completion, end-to-end accuracy remained far below supervised training, rising only from $33.0\%$ (single-response) to $39.6\%$ (multi-turn) across all attempts and trailing trained references in all $234$ complete runs by a median of $35.79$ points ($31.60$ points taking each configuration's best complete run; minimum shortfall $0.60$ points on width-two SVHN). Yet every one of the $234$ complete submissions satisfied Eq.~\eqref{eq:fits} on every turn ($37$ of the $40$ incomplete multi-turn runs also had room on every turn for the compact reference; formatting sensitivity in Appendix~\ref{app:lengths}). On MNIST, for instance, the smallest Kronecker model, $(1,1)$, expands $2{,}154$ integers into $814{,}090$ parameters, and a trained reference reaches $94.37\%$ accuracy in $4{,}840$ standard tokens or $4{,}778$ lossless compact tokens. Astra completed all four single-response and four two-turn attempts using at least $4{,}817$ comment-excluded tokens in a single response, so Proposition~\ref{prop:decimal} and Eq.~\eqref{eq:sandwich} give
\begin{equation}
 4{,}307 \le L^\star(0.9437) \le 4{,}778 \le 4{,}817 .
 \label{eq:mnist_sandwich}
\end{equation}
Despite having room for a $94.37\%$ solution, Astra peaked at $51.66\%$ in one response and $62.60\%$ across two turns.

\begin{figure}[t]
\centering
\includegraphics[width=\columnwidth]{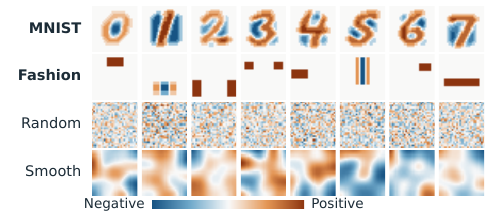}
\caption{\textbf{Decoded first-layer filters at width eight.} Top rows show the first multi-turn generation on MNIST and Fashion-MNIST; bottom rows show one Gaussian draw before and after smoothing.}
\label{fig:filters}
\end{figure}

\begin{figure*}[t]
\centering
\includegraphics[width=\textwidth]{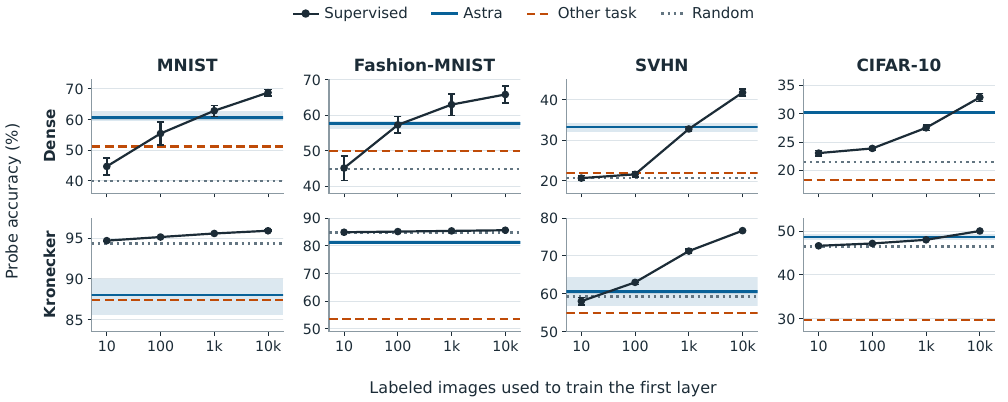}
\caption{\textbf{Calibrating first-layer features along supervised learning curves.} Black curves plot mean full-data probe accuracy ($\pm 1$ SD over five replicates) for first layers trained on $m\in\{10,100,1{,}000,10{,}000\}$ labeled images, averaged across the five dense widths (top) or seven Kronecker pairs (bottom; panel-specific vertical ranges). Blue lines and bands show Astra's four-round mean and range; orange dashed and gray dotted lines show partner-task (\emph{Other task}) and matched \emph{Random} baselines.}
\label{fig:samplecurve}
\end{figure*}

\subsection{First-layer feature comparisons}\label{sec:controls}

\paragraph{Small fully connected layers.}
In narrow dense networks, Astra's first layers outperform matched Gaussian weights in all $20$ configuration means and $78$ of $80$ trials ($+13.75$ points on average), and outperform partner-task layers in $19$ of $20$ configurations ($+10.13$ points; $19/20$ configuration means and $74/80$ trials beat both controls simultaneously; Table~\ref{tab:controls}). Decoded width-eight filters trace recognizable digits zero through seven on MNIST, contrast-paired centered digits on SVHN, and broad garment-region comparisons on Fashion-MNIST (Figures~\ref{fig:concept}B and~\ref{fig:filters}), while wider layers ($h\in\{16,32\}$) expand into full garment silhouettes, multi-slant digit banks, and chromatic or spatial-frequency filters on CIFAR-10 (Appendix~\ref{app:gallery}). Supplementary controls confirm that this dense advantage persists after zeroing or median-centering biases ($+9.43$ and $+9.03$ points vs.\ partner tasks), against validation-tuned spatially smoothed noise ($+9.16$ points across $19/20$ configurations, reversing only at MNIST $h=32$, $75.29\%$ vs.\ $76.79\%$, versus $+17.58$ points at $h=8$; Figure~\ref{fig:filters}), and against pixel permutations ($+11.24$ points; Appendix~\ref{app:bias}).

\begin{table}[t]
\centering
\caption{\textbf{First-layer common-probe advantages (pp).} Means across five dense widths or seven Kronecker pairs subtract matched Gaussian (\emph{Random}) or partner-task (\emph{Other}) controls.}
\label{tab:controls}
\small\setlength{\tabcolsep}{4.2pt}
\begin{tabular}{@{}lrrrr@{}}
\toprule
& \multicolumn{2}{c}{Dense} & \multicolumn{2}{c}{Kronecker}\\
\cmidrule(lr){2-3}\cmidrule(l){4-5}
Dataset & Random & Other & Random & Other\\
\midrule
MNIST & $+20.78$ & $+9.54$ & $-6.33$ & $+0.59$\\
Fashion-MNIST & $+12.90$ & $+7.84$ & $-3.58$ & $+27.57$\\
SVHN & $+12.58$ & $+11.25$ & $+1.22$ & $+5.72$\\
CIFAR-10 & $+8.76$ & $+11.88$ & $+2.22$ & $+19.04$\\
\midrule
Mean & $+13.75$ & $+10.13$ & $-1.62$ & $+13.23$\\
\bottomrule
\end{tabular}
\end{table}

\paragraph{Wide Kronecker layers.}
At width $1{,}024$, comparisons against random initialization and partner-task transfer follow distinct patterns (Table~\ref{tab:controls}). Against partner-task layers, generated Kronecker features score higher on all four dataset means ($+13.23$ points overall across $23$ of $28$ configurations, alongside $27$ of $28$ against pixel permutations; Appendix~\ref{app:bias}). Against matched Gaussian initialization, however, grayscale and color benchmarks diverge: Astra trails random weights in all $14$ grayscale configurations ($-6.33$ points on MNIST, $-3.58$ on Fashion-MNIST) while averaging positive leads on SVHN ($+1.22$ points, $5/7$ configurations) and CIFAR-10 ($+2.22$ points, $5/7$ configurations; $-1.62$ points overall, and $+1.12$ points at $(16,8)$ across all four datasets). Auxiliary width controls illustrate how strong the untrained baseline becomes at width $1{,}024$: widening an ordinary random dense ReLU layer on MNIST from $32$ to $1{,}024$ units lifts probe accuracy from $64.42\%$ to $94.49\%$, whereas dropping ReLU returns accuracy to the raw-pixel linear level ($86.35\%$ vs.\ $86.12\%$; Appendix~\ref{app:width}).

\subsection{Learning-curve calibration of features}\label{sec:samplecurve}

Figure~\ref{fig:samplecurve} compares generated features across both architectural families against first layers trained on $m\in\{10,100,1{,}000,10{,}000\}$ labeled images. In six of the eight family-benchmark panels (all four dense benchmarks plus Kronecker on SVHN and CIFAR-10), Astra's zero-shot features exceed both random initialization and partner-task transfer, falling between the $100$- and $1{,}000$-image supervised means on dense MNIST and Fashion-MNIST, between $1{,}000$ and $10{,}000$ images on dense SVHN, dense CIFAR-10, and Kronecker CIFAR-10, and between $10$ and $100$ images on Kronecker SVHN (averaging dense widths $8,16,$ and $32$ shifts both grayscale dense brackets to $10$--$100$ images while keeping RGB dense brackets above $1{,}000$; Appendix~\ref{app:samplecurve}). In the remaining two panels, grayscale Kronecker on MNIST and Fashion-MNIST, untrained width-$1{,}024$ random features already reach $94.4\%$ and $84.8\%$, within $1.5$ and $0.8$ percentage points of $10{,}000$-image supervised training ($95.9\%$ and $85.6\%$); Astra reaches $88.0\%$ and $81.2\%$, exceeding partner-task features ($87.4\%$ and $53.7\%$) while falling below that nearly flat random-to-supervised curve.

\subsection{Readout composition stalls with fixed features}\label{sec:readout}

On the width-eight MNIST filters in Figure~\ref{fig:filters}, the classifier's original readout scored $42.50\%$, a fresh Astra rewrite reached $54.12\%$, and a label-fitted int8 readout reached $66.09\%$. Across all $192$ multi-turn classifiers, however, asking Astra to rewrite the readout on its own frozen first layer improved only $61$ networks ($44/80$ dense, $17/112$ Kronecker; family summary in Appendix~\ref{app:samplecurve}, Table~\ref{tab:readout}).

The effect splits sharply by architecture family. In dense networks, mean accuracy barely moved ($36.68\%$ to $37.12\%$, $+0.45$ points; round-mean SD $0.99$ and $1.01$): rewrites changed the predicted class on $35.3\%$ of test images on average, fixing $8.9\%$ while breaking $8.5\%$. In Kronecker networks, rewrites lowered mean accuracy in every round ($41.65\%$ to $34.01\%$, $-7.65$ points; round-mean SD $1.01$ and $1.08$, and $+0.75$ vs.\ $-8.30$ points for dense and Kronecker on doubly complete pairs; Appendix~\ref{app:variation}, Table~\ref{tab:robust}).

By contrast, fitting a label-supervised readout in the identical int8 format raised accuracy in $175$ of $192$ networks, reaching $45.50\%$ on dense ($+8.83$ points over the original readout; SD $0.40$) and $63.12\%$ on Kronecker ($+21.47$ points; SD $1.15$). In a post hoc breakdown across dense widths $h\in\{8,16,32\}$, all $48$ trials simultaneously beat random features under the common probe and gained under supervised readout fitting over both the original and rewritten heads (mean $+13.42$ vs.\ $+0.74$ points; Appendix~\ref{app:samplecurve}, Table~\ref{tab:densewidths}). Among the $188$ structurally complete rewrites, the compactly serialized supervised readout fit within Astra's readout token budget in every case and scored higher in $172$ comparisons ($67/79$ dense, $105/109$ Kronecker; Appendix~\ref{app:rewrite}), showing that large accuracy gains remain expressible on the identical frozen features within Astra's emitted readout length.

\section{Discussion}\label{sec:discussion}

Across completed runs, end-to-end accuracy trails supervised training by wide margins even though accurate reference solutions fit inside Astra's emitted token budgets (Section~\ref{sec:e2e}). Layer-wise probing and intervention show that this shortfall reflects an asymmetry between feature writing and classification rather than uniform failure across the network: GPT-6.3 Astra translates symbolic task descriptions into task-tailored first-layer detectors across all narrow dense benchmarks and RGB Kronecker benchmarks (Sections~\ref{sec:controls}--\ref{sec:samplecurve}), yet fails to improve mean accuracy when rewriting the classification readout on its own frozen features (Section~\ref{sec:readout}).

\subsection{Diagnostic pitfalls of readout recovery}

A natural diagnostic for generated representations is to freeze the synthesized backbone, fit a supervised classification head, and treat a large accuracy gain over the original zero-shot network as evidence of strong features. Comparing our two architectural families shows why this single-metric inference is unreliable. Of the $175$ multi-turn trials where label-fitted int8 readouts improved accuracy, $67$ had below-random common-probe features ($\Delta_P<0$), all occurring in wide Kronecker networks ($23$ of $28$ wide configurations, and $17$ of $28$ after averaging the four rounds per configuration; Appendix~\ref{app:samplecurve}, Figure~\ref{fig:recovery}). Comparing label-fitted heads on Astra's features against label-fitted heads on matched random features exposes two opposite regimes (Appendix~\ref{app:samplecurve}, Tables~\ref{tab:readout}--\ref{tab:readds}). In narrow dense networks, fitting a head on random features reaches $31.72\%$ on average, still $4.95$ points below Astra's original zero-shot classifier ($36.68\%$), whereas substituting Astra's generated features adds $+13.78$ points ($45.50\%$). In wide Kronecker networks, by contrast, fitting a head on random features already reaches $58.66\%$, leaping $+17.00$ points ahead of Astra's original classifier ($41.65\%$), while replacing random features with Astra's adds only $+4.46$ points under the prescribed solver ($63.12\%$, versus $-1.62$ points under the common probe). Across every benchmark, wider factored layers exhibit larger post-fit accuracy gains alongside smaller feature advantages over random initialization. Even in wide Kronecker layers, consistently beating partner-task features indicates intentional task-oriented structure rather than unstructured noise: on grayscale tasks where an isotropic $1{,}024$-unit random ReLU basis already nearly matches $10{,}000$-image training, dedicating factors to specialized templates can reduce coverage relative to random projections, whereas on RGB tasks with larger supervised headroom that structure yields modest net gains. Benchmarks for weight-space synthesis must therefore pair readout refitting with matched random and cross-task controls so that unexploited head capacity is not misattributed to learned feature design.

\subsection{What first-layer weights leave unspecified}

Why does disclosing $(W_1,b_1)$ verbatim in a fresh prompt fail to rescue zero-shot readout synthesis? As an explanatory unstandardized ridge model with penalty $\alpha>0$ (matching Eq.~\eqref{eq:replacement} at $\alpha=\lambda v$), for centered post-ReLU activations $H$ and centered one-hot targets $Y$ across $n$ images with feature covariance $\Sigma_{HH}=H^\top H/n$ and label-feature cross-covariance $\Sigma_{YH}=Y^\top H/n$ (whose class-$c$ row is $\pi_c(\mu_c-\mu)^\top$ for class prevalence $\pi_c$ and means $\mu_c,\mu$), the unconstrained slope is
\begin{equation}
 W_2^\star=\Sigma_{YH}(\Sigma_{HH}+\alpha I)^{-1},
 \label{eq:ridgeopt}
\end{equation}
with intercept $b_2^\star=\bar y-W_2^\star\bar h$. Inspecting $(W_1,b_1)$ fixes single-image unit responses, yet without data leaves ReLU firing rates, feature moments $(\bar h,\Sigma_{HH})$, and cross-moments $(\bar y,\Sigma_{YH})$ implicit. Balancing class logits requires anticipating template co-activation and activation scales across natural inputs, quantities that regression estimates from data but zero-shot synthesis must guess from metadata. Beyond missing data statistics, multi-layer composition over raw decimal arrays may also tax text-domain arithmetic even at small scales (Section~\ref{sec:scale}). Progressively disclosing $(\bar h,\Sigma_{HH})$ versus $(\bar y,\Sigma_{YH})$ on frozen layers, complementing channel summaries in \citet{hindi}, alongside a control retaining first-turn design notes without statistics, can separate missing activation moments from lost conversational context and matrix-composition limits.

\subsection{Scope and limitations}

This study evaluates four independent generation rounds per configuration from GPT-6.3 Astra at medium reasoning effort across a 48-configuration grid (design provenance in Appendix~\ref{app:protocol}). As an evaluation of a frontier language model, these results provide an empirical snapshot of explicit zero-shot weight generation rather than a theoretical bound on WSP. Advances in weight representations, tokenization, structured decoding, or test-time synthesis could alter or overcome the bottlenecks observed here, and we hope our layer-wise diagnostic framework helps measure that progress. Three scope boundaries apply:
\begin{itemize}
\setlength{\itemsep}{1pt}\setlength{\parskip}{0pt}\setlength{\topsep}{2pt}
\item \textbf{Coupled width and structure:} Because our two families vary width and factorization jointly, primary controls compare layers within each architecture.
\item \textbf{Probe vs.\ prescribed solver:} Moving from the float64 probe ($\Delta_P$) to prescribed int8 readouts changes standardization, rank-$K_2$ structure, quantization, and nonconvex optimization (Appendix~\ref{app:solver}).
\item \textbf{Prompting interface:} Standalone readout rewriting tests one zero-shot prompting interface rather than bounding internal arithmetic capability.
\end{itemize}

\section{Conclusion}\label{sec:conclusion}

Explicit decimal notation severely restricts the scale of networks a language model can write as text, yet within compact vision classifiers, token capacity does not explain why completed zero-shot runs trail supervised training. Across four benchmarks, every completed GPT-6.3 Astra classifier had room within each turn's emitted tokens for a more accurate trained solution, and supervised int8 heads likewise fit inside completed readout rewrites while lifting mean accuracy. Layer-wise analysis traces this gap to a dissociation between feature writing and logit calibration: narrow generated layers encode interpretable, task-specific detectors that beat random and cross-task baselines, whereas zero-shot readout rewrites stall even with frozen weights disclosed verbatim. Moreover, wide Kronecker layers yield large accuracy jumps under supervised head refitting even where generated features trail untrained random projections, showing that post-fit recovery alone can misattribute unexploited head capacity to feature quality.

Future WSP evaluations should therefore validate generated models empirically and pair readout refitting with matched random and cross-task controls. Closing the readout gap points beyond raw decimal lists toward compact activation summaries or structured weight interfaces.

\section*{AI Use Statement}
GPT-6.3 Astra generated the classifiers and fresh readouts analyzed in this study. Generative AI assistants contributed to research framing, experimental design, implementation, literature review, manuscript drafting, revision, and figure preparation. Deterministic audit scripts accompanying the supplement verify decoded weights, structural completion, token-length fits, generated table blocks, and primary quantitative comparisons; the author reviewed and verified the manuscript text, mathematical arguments, and bibliographic citations against primary sources and evaluation outputs.

\section*{Impact Statement}
A syntactically complete weight file emitted by a language model can implement an inaccurate classifier despite containing visually interpretable filters. Practitioners considering weight-space programming for downstream applications should never deploy zero-shot generated networks without empirical validation on representative held-out data. Our study evaluates public academic vision benchmarks and introduces diagnostic controls that clarify failure modes of text-based parameter generation.

\clearpage
\appendix
\onecolumn
\small
\section{Protocol and length checks}\label{app:protocol}
\subsection{Datasets and preprocessing}

All evaluations use the official training and test splits, and no test images or labels ever enter training, validation selection, or prompts. Earlier exploratory runs on these same benchmarks informed the replication design. Input pixels are rescaled to $[0,1]$ and normalized channel-wise by subtracting the means and dividing by the standard deviations listed below. For cropped SVHN, classification targets the center digit, mapping digit zero to class index 0 and excluding the extra split. Every prompt states the exact class order.

\begin{center}
\begin{tabular}{@{}lrrrr@{}}
\toprule
Dataset & Train & Test & Means & Standard deviations\\
\midrule
MNIST & 60,000 & 10,000 & 0.1307 & 0.3081\\
Fashion-MNIST & 60,000 & 10,000 & 0.2860 & 0.3530\\
SVHN & 73,257 & 26,032 & (0.4377, 0.4438, 0.4728) & (0.1980, 0.2010, 0.1970)\\
CIFAR-10 & 50,000 & 10,000 & (0.4914, 0.4822, 0.4465) & (0.2470, 0.2435, 0.2616)\\
\bottomrule
\end{tabular}
\end{center}

\subsection{Prompts and multi-turn scheduling}

Each prompt requests an explicit numerical classifier, permits optional comment lines beginning with \texttt{\#}, and states that the evaluator ignores executable code, pads omitted entries with zeros, and scores classification accuracy. GPT-6.3 Astra receives no external tools, sample images, or evaluation feedback.

For a row-major input grid $X\in\R^{r\times c}$, the Kronecker first layer uses factors $A_i\in\R^{32\times r}$, $B_i\in\R^{32\times c}$, and $u_j,v_j\in\R^{32}$, while the readout uses $F_i\in\R^{2\times32}$ and $G_i\in\R^{5\times32}$. Alongside Eq.~\eqref{eq:kron}, the prompt provides the equivalent two-dimensional grid form
\begin{equation}
 H=\mathrm{ReLU}\left(\sum_i A_i X B_i^\top+\sum_j u_jv_j^\top\right),
 \qquad Z=\sum_i F_i H G_i^\top,\qquad f(x)_{5p+q}=Z_{pq}+(b_2)_{5p+q},
\end{equation}
under zero-based indexing. All tensor scales are requested on the first turn, each turn specifies the exact row indices to emit (including all-zero rows), and the final response is required to conclude with \texttt{END}. Full prompt templates and raw responses are archived in the supplement.

\paragraph{Generation protocol.}
Every API call targeted \texttt{gpt-6.3-astra} at medium reasoning effort using the default service tier and an eight-hour background completion window. Configured total token caps (covering internal reasoning plus visible output) ranged from $14{,}000$ to $128{,}000$ tokens for single-response calls and from $24{,}000$ to $32{,}000$ tokens per turn in multi-turn conversations, as listed per configuration in the supplement. Multi-turn requests retain prior assistant responses within the same conversation thread, whereas neither initial synthesis nor standalone readout regeneration receives target images, activation summaries, or test scores.

We executed four independent rounds across every configuration and schedule, traversing configurations in a fixed shuffled order within each round and collecting multi-turn classifiers and their paired fresh readouts prior to single-response runs. Two transient server errors that returned no usable text were retried with identical payloads, and one authentication rejection produced no output; no completed API response was ever discarded or regenerated based on length, formatting, or accuracy. Across the study, we collected $384$ classifier submissions: $192$ single-response runs ($192$ model responses) and $192$ multi-turn runs ($584$ model responses across two to eight turns). Adding the $192$ standalone single-turn readout rewrites brings the archive to $968$ model responses in total.

\paragraph{Design history and replication scope.}
An initial exploratory sweep collected $112$ submissions across $56$ dataset-architecture pairs under the two schedules (including three larger configurations on each grayscale dataset and one on each RGB dataset). Before collecting the primary outputs analyzed in this paper, we fixed the $12$ architectures attempted on all four datasets ($20$ dense and $28$ Kronecker configurations; $48$ configurations total) regardless of whether their exploratory runs had completed or performed well, excluding all exploratory runs from our estimates while reusing prompts, trained references, and shared random control draws where available. Although we locked the architecture grid, control comparisons, and scoring rules in a dated local protocol prior to requesting the $968$ new responses, this record does not constitute an external preregistration. We treat the median-centering bias check, the post hoc readout length test, and the joint quadrant counts in Figure~\ref{fig:recovery} as complementary descriptive analyses.

\subsection{Parsing and coverage}\label{app:parser}

To decode a submission, we concatenate its turns and retain the first occurrence of each required row index that matches the prescribed length. When no occurrence has the exact length, our primary parser retains the first recognizable row at that index, truncating excess entries or right-padding missing entries with zeros, while entirely omitted rows default to zero. Under both primary and strict parsers, integer entries are clipped to $[-127,127]$ and multiplied by the first parsed scale for their tensor (missing scales default to zero; nonpositive scales mark a submission incomplete while multiplying directly, though no nonpositive scales occurred in the $968$ archived responses). Structural completeness requires a positive scale for every tensor and an exact-length row for every required index, without gating on the required trailing \texttt{END} token.

Switching to a strict parser that discards malformed rows altogether alters $69$ single-response and $26$ multi-turn accuracies, shifting overall schedule means only slightly from $33.0\%$ and $39.6\%$ to $31.14\%$ and $39.10\%$, respectively. Re-evaluating linear probes on strictly decoded first layers yields mean advantages over Gaussian initialization of $+13.39$ percentage points for dense networks and $-1.59$ points for Kronecker networks, and a $+8.80$-point dense advantage over spatially smoothed noise. All $234$ structurally complete submissions decode identically under both rules.

\subsection{Trained references and token counts}\label{app:lengths}
Supervised reference networks are trained jointly by cross-entropy loss with AdamW \citep{adamw} for $20$ epochs on the full training split (seed $0$, batch size $1{,}024$, weight decay $10^{-4}$, and a one-cycle learning rate peaking at $0.005$ after $10\%$ warmup). Each tensor's scale equals its maximum absolute parameter divided by $127$ rounded to six significant digits (or $1$ if identically zero), after which weights are divided by the scale, rounded, and clipped to $[-127,127]$. Reported reference accuracies always evaluate these decoded quantized tensors.

We count visible tokens with \tok{} as a public convention without assuming Astra's internal tokenizer (visible output reached $38{,}554$ single-turn and $197{,}879$ multi-turn tokens among complete runs, and $45{,}253$ and $201{,}465$ overall). Before counting $b_t$ on turn $t$, we strip \texttt{\#}-prefixed comment lines and join remaining lines with single newlines. Compact references $s_{\rm ref}^{(t)}$ omit optional spaces after colons and around equality signs plus leading zeros in fractional scales, preserving exact turn-by-turn rows and bit-exact decoded tensors. Across complete submissions, the smallest per-turn margin $b_t - \ell(s_{\rm ref}^{(t)})$ is $12$ tokens (single) and $0$ tokens (multi-turn). In a post hoc check applying identical spacing compaction to Astra's outputs, references still fit in $83/234$ complete classifiers (median deficit $34.67$ vs.\ $35.79$ points overall) and $10/188$ complete readouts, with median tightest-turn shortfalls of $30$ tokens and $6$ tokens on the remainder.

\paragraph{Worked length check on MNIST $(1,1)$.}
For the smallest MNIST Kronecker classifier, standard serialization occupies $4{,}840$ tokens and compact lossless serialization occupies $4{,}778$ tokens, headers and end marker included. Astra's four complete single responses consumed $4{,}817$, $5{,}007$, $4{,}820$, and $4{,}818$ comment-excluded tokens. Under the two-turn schedule, the compact reference requires $2{,}390$ and $2{,}387$ tokens on turns one and two; checking Eq.~\eqref{eq:fits} separately on each turn prevents spare budget on one turn from masking an overrun on another.

\paragraph{Configuration coverage in completion summaries.}
Whereas every one of the $48$ configurations achieved at least one complete multi-turn generation, only $28$ configurations completed in a single response (Table~\ref{tab:coverage}). Pooling all $234$ complete submissions therefore weights architectures that complete more reliably under both schedules more heavily. Averaging complete deficits within each configuration first and taking the median across all $48$ configuration means yields a slightly larger deficit of $38.04$ percentage points, whereas retrospectively selecting the single most accurate complete generation in each configuration yields a median deficit of $31.60$ points.

\begin{table}[!ht]
\centering
\caption{\textbf{Completion frequency across the four replication rounds.} Entries count how many of the $48$ configurations completed $0, 1, 2, 3,$ or all $4$ generations under each schedule.}
\label{tab:coverage}
\small
\begin{tabular}{@{}lrrrrrr@{}}
\toprule
& \multicolumn{5}{c}{Number of complete generations} &\\
\cmidrule(lr){2-6}
Schedule & 0 & 1 & 2 & 3 & 4 & Total\\
\midrule
Single response & 20 & 4 & 6 & 6 & 12 & 48\\
Multiple turns & 0 & 4 & 6 & 16 & 22 & 48\\
\bottomrule
\end{tabular}
\end{table}

\paragraph{Anatomy of incomplete submissions and decoder scope.}
All $968$ archived responses returned status \texttt{completed}. Incomplete submissions used at most $93.5\%$ of the single-response cap and $91.0\%$ of any multi-turn cap. All $40$ incomplete multi-turn submissions failed solely through incorrect row widths, affecting the first layer in $39$ cases and the readout in one (Table~\ref{tab:incomplete}). Across both schedules, the compact reference fit turn by turn in $294/384$ submissions; whether shorter accurate solutions exist in the remaining $90$ is unknown. Maintaining exact row widths across thousands of explicit integers is thus a distinct failure mode even within budget. Proposition~\ref{prop:decimal} governs explicit scalar lists rather than loops or seeded generators, and on SVHN the majority class accounts for ${\sim}19.6\%$ of test images versus $10\%$ uniform chance.

\begin{table}[!ht]
\centering
\caption{\textbf{Structural breakdown of incomplete classifier submissions.} Row-index presence and exact row-width counts follow the primary evaluator across all $384$ end-to-end attempts (zero runs had missing or nonpositive tensor scales).}
\label{tab:incomplete}
\small
\begin{tabular}{@{}lrr@{}}
\toprule
Category & Single response & Multiple turns\\
\midrule
Total attempts & 192 & 192\\
Structurally incomplete & 110 & 40\\
\midrule
Missing row indices only & 31 & 0\\
Wrong row entry count only & 53 & 40\\
Missing indices and wrong entry count & 26 & 0\\
\midrule
\multicolumn{3}{@{}l}{\emph{Overlapping properties among incomplete runs}}\\
Trailing \texttt{END} marker present & 109 & 40\\
Compact reference fits turn by turn & 23 & 37\\
\bottomrule
\end{tabular}
\end{table}

\clearpage
\section{Architecture and control comparisons}\label{app:sweepoverview}

\subsection{Factored compression at fixed hidden width}

To verify that sums of Kronecker products preserve supervised expressivity at width $1{,}024$, we trained unconstrained $1{,}024$-unit dense classifiers on each benchmark under the identical 20-epoch AdamW protocol (no Astra generations were attempted at dense width $1{,}024$ because their decimal descriptions require $1.63\text{M}$ to $6.32\text{M}$ tokens). Comparing those dense models against the largest tested Kronecker configuration under $128{,}000$ standard tokens confirms that $24.1\times$ to $79.0\times$ token compression changes supervised test accuracy by at most $1.55$ percentage points (Table~\ref{tab:width}).

\begin{table}[!ht]
\centering
\caption{\textbf{Supervised compression check at hidden width 1,024.} Test accuracy (\%), accuracy difference (factored minus dense, in points), standard reference token counts, and dense-to-factored token ratios.}
\label{tab:width}
\small
\begin{tabular}{@{}lrrrrrrr@{}}
\toprule
& Dense & $(K_1,K_2)$ & Factored & Difference & Dense tokens & Factored tokens & Ratio\\
\midrule
MNIST & 98.43 & $(16,8)$ & 98.08 & $-0.35$ & 1,634,461 & 67,790 & $24.1\times$\\
Fashion-MNIST & 90.24 & $(16,8)$ & 88.69 & $-1.55$ & 1,634,461 & 67,790 & $24.1\times$\\
SVHN & 83.72 & $(9,5)$ & 84.85 & $+1.13$ & 6,320,285 & 80,016 & $79.0\times$\\
CIFAR-10 & 56.59 & $(9,5)$ & 55.56 & $-1.03$ & 6,320,285 & 80,016 & $79.0\times$\\
\bottomrule
\end{tabular}
\end{table}

\subsection{Effect of width and ReLU nonlinearity on random baselines}\label{app:width}

Table~\ref{tab:width2} isolates how hidden width and the ReLU nonlinearity strengthen unstructured Gaussian random features under our common linear probe. Removing the ReLU at width $1{,}024$ collapses probe accuracy back to the level of direct ridge regression on raw pixels (within $0.3$ points on every benchmark), whereas wide ReLU projections climb dramatically, reaching $94.49\%$ on MNIST and $59.96\%$ on SVHN. This sharp rise explains why wide Kronecker layers can encode genuine spatial organization (beating pixel permutations by $+17.16$ points on average) while still trailing wide nonlinear random projections.

\begin{table}[!ht]
\centering
\caption{\textbf{Common-probe accuracy on raw pixels and unstructured random dense layers (\%).} Random dense columns average $50$ Gaussian draws shared across rounds.}
\label{tab:width2}
\small
\begin{tabular}{@{}lrrrrrr@{}}
\toprule
& &\multicolumn{4}{c}{Dense with ReLU} & Dense without ReLU\\
\cmidrule(lr){3-6}
Dataset & Pixels & 32 & 128 & 512 & 1,024 & 1,024\\
\midrule
MNIST & 86.12 & 64.42 & 84.27 & 92.30 & 94.49 & 86.35\\
Fashion-MNIST & 81.24 & 66.57 & 77.69 & 83.08 & 84.88 & 81.16\\
SVHN & 24.65 & 23.46 & 34.68 & 52.02 & 59.96 & 24.41\\
CIFAR-10 & 40.72 & 29.14 & 37.23 & 43.54 & 46.00 & 40.46\\
\bottomrule
\end{tabular}
\end{table}

\subsection{Bias calibration and spatial permutation controls}\label{app:bias}

To verify that cross-task transfer deficits in dense networks do not merely reflect mismatched bias offsets across differently normalized datasets, we evaluated two bias-equalized variants: setting first-layer biases to zero on both native and transferred layers, and setting each unit's bias to the negative median of its bias-free preactivation on the target fitting split (estimated outside the validation fold during $\lambda$ selection and recomputed on the full training split for the final probe). Under median centering, native target-task layers outperform transferred layers in all $20$ configuration means ($+9.03$ points overall; Table~\ref{tab:bias}; restricting unadjusted transfer to the $66$ dense trials with both original classifiers complete similarly gives $+10.05$ points).

\begin{table}[!ht]
\centering
\caption{\textbf{Bias-adjusted transfer and spatial permutation controls.} Columns 2--4 report native minus transferred probe accuracy (points) for dense layers under original, zeroed, and median-centered biases. Column 5 compares zero-bias generated filters against smoothed noise, and Columns 6--7 compare generated layers against $20$ row-and-column pixel permutations.}
\label{tab:bias}
\small
\begin{tabular}{@{}lrrrrrr@{}}
\toprule
& \multicolumn{3}{c}{Dense transfer} & No bias & \multicolumn{2}{c}{Spatial permutation}\\
\cmidrule(lr){2-4}\cmidrule(l){6-7}
Dataset & Original & Zero & Median & vs.\ smooth & Dense & Kronecker\\
\midrule
MNIST & $+9.54$ & $+10.26$ & $+9.34$ & $+7.72$ & $+24.30$ & $+40.28$\\
Fashion-MNIST & $+7.84$ & $+6.82$ & $+6.27$ & $+0.92$ & $+7.04$ & $+1.35$\\
SVHN & $+11.25$ & $+10.69$ & $+10.60$ & $+12.64$ & $+11.31$ & $+21.61$\\
CIFAR-10 & $+11.88$ & $+9.93$ & $+9.91$ & $+4.25$ & $+2.31$ & $+5.40$\\
\midrule
Mean & $+10.13$ & $+9.43$ & $+9.03$ & $+6.38$ & $+11.24$ & $+17.16$\\
\bottomrule
\end{tabular}
\end{table}

\clearpage
\section{Frozen features and readout fitting}\label{app:probe}

\subsection{Linear probes and control distributions}
We hold out a stratified validation split of $5{,}999$ training images on MNIST, $6{,}000$ on Fashion-MNIST, $7{,}326$ on SVHN, and $5{,}000$ on CIFAR-10 to select ridge penalty $\lambda\in\{10^{-7},10^{-6},\ldots,10^2\}$ by validation accuracy (breaking ties toward stronger regularization) before refitting on $100\%$ of the official training split. The common unrestricted probe standardizes post-ReLU coordinates using moments from the active fitting split and solves the one-hot ridge normal equations in IEEE double precision with an unpenalized bias, automatically zeroing constant dead units.

For each configuration, we sample $50$ independent zero-bias Gaussian first layers with entry standard deviation $d^{-1/2}$ in dense models and factor standard deviation $(dK_1)^{-1/4}$ in Kronecker models, quantizing each tensor identically to the references. Spatially smoothed dense controls convolve each channel of those exact $50$ Gaussian draws with two-dimensional Gaussian kernels of standard deviation $\sigma\in\{1,2,4\}$ pixels (reflected boundaries, $4\sigma$ truncation), restore the pre-smoothing Frobenius norm prior to int8 quantization, and select the best $\sigma$ per draw by validation probe accuracy (breaking ties toward smaller $\sigma$). Spatial permutation controls apply $20$ shared row-and-column index permutations per dataset across all channels and units, preserving Kronecker rank structure.

\subsection{Prescribed int8 readout solvers}
\begin{figure}[!ht]
\centering
\includegraphics[width=.96\textwidth]{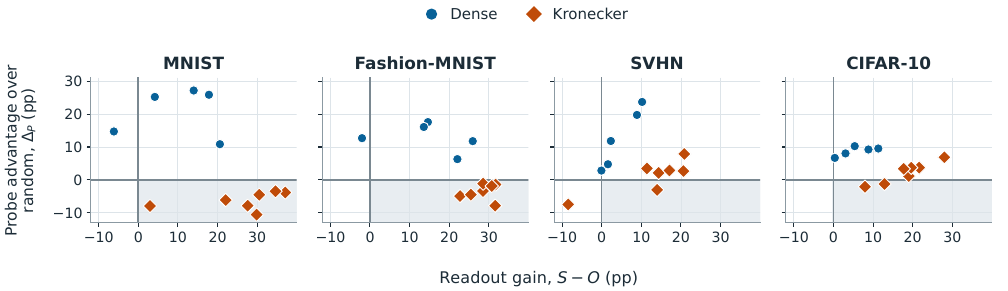}
\caption{\textbf{Large readout gains often coexist with sub-random features.} Four-round configuration means plot prescribed readout gain ($S-O$) against common-probe advantage over random features ($\Delta_P$); in the shaded region, fitting the readout helps despite $\Delta_P<0$.}
\label{fig:recovery}
\end{figure}

Throughout the appendix tables and Figure~\ref{fig:recovery}, $O$, $N$, $S$, and $R$ denote test accuracies under Astra's original readout, a fresh zero-shot readout rewrite, a label-fitted prescribed int8 readout on Astra's frozen features, and a label-fitted prescribed int8 readout on matched Gaussian random features, respectively. When fitting readouts $S$ and $R$ in the architecture's prescribed format, hidden activations remain on their native unstandardized scales because per-coordinate rescaling alters Kronecker factorability. With centered $n$-sample activation matrix $H$, centered one-hot target matrix $Y$, hidden dimension $h_{\mathrm{dim}}$, and mean coordinate variance $v=\mathrm{tr}(H^\top H)/(n h_{\mathrm{dim}})$ providing scale-invariant regularization weighting across globally rescaled layers, we minimize
\begin{equation}
 \min_{W\in\mathcal W}\ n^{-1}\|HW^\top-Y\|_F^2+\lambda v\|W\|_F^2,
 \qquad \mathcal W=\R^{10\times h_{\mathrm{dim}}}\ \text{or}\
 \left\{\sum_{i=1}^{K_2}F_i\otimes G_i\right\}.
 \label{eq:replacement}
\end{equation}
Dense readouts admit a direct closed-form solve, quantized directly to int8 alongside the intercept. For rank-$K_2$ Kronecker readouts, reshaping the unconstrained ridge matrix from indices $(a,b;i,j)$ to $(a,i;b,j)$ yields a $64\times 160$ matrix on which each Kronecker term corresponds to a rank-one outer product; we initialize from its top-$K_2$ singular vectors, run $20$ orthonormalized continuous alternating-least-squares sweeps, balance factor norms via a final SVD, quantize the stacked factor tensors $F=(F_1,\ldots,F_{K_2})$ and $G=(G_1,\ldots,G_{K_2})$ using one shared scale per tensor across all $K_2$ terms (serialized as \texttt{A2} and \texttt{B2}), expand the decoded slope $\widehat W=\sum_{i=1}^{K_2}\widehat F_i\otimes\widehat G_i$, and quantize the intercept $\bar y-\widehat W\bar h$ with its own scale prior to validation scoring (this procedure provides a constructive format-matched fit rather than exact discrete optimization over quantized rank-$K_2$ tensors). Across the $2{,}400$ random-feature prescribed fits ($R$), $1{,}600$ reuse archived draws from the common configurations and $800$ extend the identical seeds to the remaining $16$ replication configurations.

\subsection{Standalone readout regeneration and length verification}\label{app:rewrite}

To request a fresh zero-shot readout ($N$), we serialize each decoded multi-turn first layer (including any zero-padded entries), verify exact re-decoded tensor equality, and embed those weights inside a new single-turn prompt requesting the $10h+10$ dense or $224K_2+10$ Kronecker readout integers and scales within a $24{,}000$-token cap. Astra returned structurally complete readouts on $79/80$ dense and $109/112$ Kronecker requests ($188/192$ overall). Serializing each corresponding label-fitted readout $S$ in compact lossless form (scales followed by value rows and \texttt{END}) fits inside Astra's comment-excluded readout token count in all $188$ complete rewrites (minimum margin $2$ tokens), with $S$ outperforming $N$ in $67/79$ dense and $105/109$ Kronecker comparisons ($172/188$ total).

\subsection{Alternating-solver numerical sensitivity}\label{app:solver}
In an exploratory replay of a pilot SVHN $(2,2)$ layer excluded from our replication data, changing execution device and CPU thread settings between a single-thread CPU solve and a GPU-plus-four-thread solve shifted the unique validation-optimal ridge penalty from $\lambda=10^{-2}$ ($28.95\%$ test accuracy) to $\lambda=1$ ($46.81\%$). Because continuous alternating least squares followed by shared-scale factor quantization over nonconvex rank-$K_2$ sets can diverge across floating-point trajectories, we base all primary representation claims on the convex double-precision common probe ($\Delta_P$) and treat prescribed Kronecker fits ($S$ and $R$) as constructive feasibility demonstrations.

\clearpage
\section{Training curves and dataset breakdowns}\label{app:samplecurve}

\subsection{Stratified subset construction and learning-curve protocol}

For each sample budget $m\in\{10,100,1{,}000,10{,}000\}$, we allocate each class the floor of its proportional training share and assign remaining slots to the largest fractional remainders (breaking ties toward smaller class indices; at $m=10$, every class receives one image except on imbalanced SVHN, where digit 1 receives two and digit 9 receives zero). Subsets are sampled without replacement outside the readout validation fold, nested across increasing $m$, and shared across architectures within each of the five replicates. Each replicate shares a single random initialization across budgets, trains both layers for $20$ epochs of ten shuffled minibatches of size $m/10$ ($200$ AdamW updates, peak learning rate $0.005$, weight decay $10^{-4}$), quantizes the first layer to int8, discards the Stage-1 head, and fits the full-data common linear probe ($m=0$ probes the quantized untrained initialization). Across all $48$ configurations, this calibration comprises $960$ trained runs and $240$ untrained initializations (Table~\ref{tab:cal}).

\begin{table}[!ht]
\centering
\caption{\textbf{Common-probe accuracy across supervised sample budgets by family and dataset.} Mean test accuracy (\%) and sample SD across five training replicates (or four generation rounds for \emph{Astra}), averaging configurations within each family first. All Stage-2 probes are fitted on the full training split.}
\label{tab:cal}
\footnotesize\setlength{\tabcolsep}{3.4pt}
\begin{tabular}{@{}llrrrrrr@{}}
\toprule
Family & Dataset & 0 & 10 & 100 & 1,000 & 10,000 & Astra\\
\midrule
Dense & MNIST & $40.4\,{\scriptstyle\pm}\,0.8$ & $44.7\,{\scriptstyle\pm}\,2.7$ & $55.4\,{\scriptstyle\pm}\,3.8$ & $62.8\,{\scriptstyle\pm}\,1.8$ & $68.8\,{\scriptstyle\pm}\,1.1$ & $60.7\,{\scriptstyle\pm}\,1.6$\\
Dense & Fashion-MNIST & $44.5\,{\scriptstyle\pm}\,1.2$ & $45.1\,{\scriptstyle\pm}\,3.4$ & $57.2\,{\scriptstyle\pm}\,2.3$ & $63.0\,{\scriptstyle\pm}\,3.0$ & $65.8\,{\scriptstyle\pm}\,2.4$ & $57.6\,{\scriptstyle\pm}\,1.1$\\
Dense & SVHN & $21.1\,{\scriptstyle\pm}\,0.3$ & $20.7\,{\scriptstyle\pm}\,0.6$ & $21.6\,{\scriptstyle\pm}\,0.6$ & $32.8\,{\scriptstyle\pm}\,0.6$ & $41.8\,{\scriptstyle\pm}\,0.9$ & $33.3\,{\scriptstyle\pm}\,1.1$\\
Dense & CIFAR-10 & $21.5\,{\scriptstyle\pm}\,0.2$ & $23.1\,{\scriptstyle\pm}\,0.5$ & $23.9\,{\scriptstyle\pm}\,0.3$ & $27.5\,{\scriptstyle\pm}\,0.5$ & $32.9\,{\scriptstyle\pm}\,0.7$ & $30.2\,{\scriptstyle\pm}\,0.2$\\
\midrule
Kronecker & MNIST & $94.4\,{\scriptstyle\pm}\,0.1$ & $94.7\,{\scriptstyle\pm}\,0.0$ & $95.2\,{\scriptstyle\pm}\,0.0$ & $95.6\,{\scriptstyle\pm}\,0.0$ & $95.9\,{\scriptstyle\pm}\,0.1$ & $88.0\,{\scriptstyle\pm}\,1.9$\\
Kronecker & Fashion-MNIST & $84.8\,{\scriptstyle\pm}\,0.1$ & $84.9\,{\scriptstyle\pm}\,0.1$ & $85.1\,{\scriptstyle\pm}\,0.1$ & $85.4\,{\scriptstyle\pm}\,0.1$ & $85.6\,{\scriptstyle\pm}\,0.1$ & $81.2\,{\scriptstyle\pm}\,0.6$\\
Kronecker & SVHN & $59.0\,{\scriptstyle\pm}\,0.4$ & $58.0\,{\scriptstyle\pm}\,1.0$ & $63.0\,{\scriptstyle\pm}\,0.5$ & $71.3\,{\scriptstyle\pm}\,0.5$ & $76.7\,{\scriptstyle\pm}\,0.2$ & $60.5\,{\scriptstyle\pm}\,3.1$\\
Kronecker & CIFAR-10 & $46.5\,{\scriptstyle\pm}\,0.2$ & $46.7\,{\scriptstyle\pm}\,0.2$ & $47.2\,{\scriptstyle\pm}\,0.2$ & $48.0\,{\scriptstyle\pm}\,0.1$ & $50.1\,{\scriptstyle\pm}\,0.1$ & $48.7\,{\scriptstyle\pm}\,0.6$\\
\bottomrule
\end{tabular}
\end{table}

Extreme bottlenecks illustrate why these curves calibrate our specific 20-epoch AdamW protocol rather than an intrinsic sample-complexity bound: at width $h=2$ on MNIST, probe accuracy on Astra's two zero-shot features reaches $35.37\%$ whereas 20-epoch AdamW on $10{,}000$ images reaches only $27.03\%$. Excluding width two increases Astra's mean dense probe advantage to $+14.88$ points over Gaussian noise and $+9.66$ points over smoothed noise.

\subsection{Dataset-level and width-stratified readout decompositions}

\begin{table}[!ht]
\centering
\caption{\textbf{Three readouts on the identical frozen features.} Family-level mean accuracy (\%) for original ($O$), fresh zero-shot ($N$), and label-fitted int8 ($S$) readouts, plus matched random features ($R$), with sample SD across four round means.}
\label{tab:readout}
\small\setlength{\tabcolsep}{4pt}
\begin{tabular}{@{}lrrrrrr@{}}
\toprule
Family & $O$ & $N$ & $S$ & $R$ & $N-O$ & $S-O$\\
\midrule
Dense & 36.68 & 37.12 & 45.50 & 31.72 & $+0.45$ & $+8.83$\\
\emph{SD} & 0.99 & 1.01 & 0.40 & -- & 0.92 & 1.35\\
\midrule
Kronecker & 41.65 & 34.01 & 63.12 & 58.66 & $-7.65$ & $+21.47$\\
\emph{SD} & 1.01 & 1.08 & 1.15 & -- & 1.56 & 2.03\\
\bottomrule
\end{tabular}
\end{table}

\begin{table}[!ht]
\centering
\caption{\textbf{Readout accuracies and paired feature contrasts by benchmark.} Scores $O, N, S,$ and $R$ are mean test accuracies (\%); paired differences are in percentage points ($20$ dense trials or $28$ Kronecker trials per row).}
\label{tab:readds}
\small\setlength{\tabcolsep}{3.6pt}
\begin{tabular}{@{}llrrrrrrrr@{}}
\toprule
Family & Dataset & $O$ & $N$ & $S$ & $R$ & $N-O$ & $S-O$ & $S-R$ & $\Delta_P$\\
\midrule
Dense & MNIST & 50.57 & 48.44 & 60.66 & 39.92 & $-2.13$ & $+10.10$ & $+20.74$ & $+20.78$\\
Dense & Fashion-MNIST & 43.09 & 46.36 & 57.93 & 44.78 & $+3.28$ & $+14.84$ & $+13.15$ & $+12.90$\\
Dense & SVHN & 28.69 & 28.51 & 33.27 & 20.71 & $-0.18$ & $+4.58$ & $+12.56$ & $+12.58$\\
Dense & CIFAR-10 & 24.36 & 25.19 & 30.15 & 21.48 & $+0.83$ & $+5.79$ & $+8.67$ & $+8.76$\\
\midrule
Kronecker & MNIST & 54.23 & 44.42 & 80.64 & 82.85 & $-9.81$ & $+26.41$ & $-2.21$ & $-6.33$\\
Kronecker & Fashion-MNIST & 49.01 & 38.20 & 77.49 & 76.89 & $-10.81$ & $+28.48$ & $+0.60$ & $-3.58$\\
Kronecker & SVHN & 38.21 & 31.94 & 51.05 & 37.44 & $-6.26$ & $+12.84$ & $+13.61$ & $+1.22$\\
Kronecker & CIFAR-10 & 25.17 & 21.46 & 43.30 & 37.44 & $-3.70$ & $+18.13$ & $+5.85$ & $+2.22$\\
\bottomrule
\end{tabular}
\end{table}

Table~\ref{tab:readds} decomposes prescribed readout recovery by dataset via the identity
\begin{equation}
 S-O = (S-R) + (R-O),
 \label{eq:identity}
\end{equation}
separating the prescribed-format feature advantage over matched random projections ($S-R$) from the gain already achieved by fitting a readout on random features ($R-O$), while Table~\ref{tab:densewidths} stratifies dense trials post hoc by hidden width. In dense networks, prescribed-format feature gains ($S-R$, $+13.78$ points overall) closely track unconstrained common-probe gains ($\Delta_P$, $+13.75$ points) on every benchmark; across widths $h\in\{8,16,32\}$, all $48$ trials simultaneously beat random features under the common probe and improve under supervised readout fitting over both $O$ and $N$, whereas width $h=2$ accounts for $11$ of the $12$ dense cases where $S\le O$. In Kronecker networks, shifting from the unconstrained probe ($\Delta_P=-1.62$ points) to prescribed readouts ($S-R=+4.46$ points) changes activation standardization, rank-$K_2$ factorization, shared-scale factor quantization, and nonconvex ALS optimization simultaneously; we therefore rely on $\Delta_P$ for primary representation comparisons.

\begin{table}[!ht]
\centering
\caption{\textbf{Post hoc width stratification of multi-turn dense trials.} Counts report trials out of $16$ per width ($48$ pooled across $h\in\{8,16,32\}$) where generated features beat matched Gaussian noise ($\Delta_P>0$) and where label-fitted int8 readouts beat original ($S>O$) or rewritten ($S>N$) readouts; means are in percentage points.}
\label{tab:densewidths}
\small\setlength{\tabcolsep}{4.2pt}
\begin{tabular}{@{}lrrrrrrr@{}}
\toprule
Width & Trials & $\Delta_P>0$ & $S>O$ & $S>N$ & $\Delta_P$ & $N-O$ & $S-O$\\
\midrule
$h=2$ & 16 & 15 & 5 & 5 & $+9.24$ & $-1.66$ & $-1.97$\\
$h=4$ & 16 & 15 & 15 & 15 & $+13.91$ & $+1.68$ & $+5.86$\\
$h=8$ & 16 & 16 & 16 & 16 & $+16.35$ & $+1.06$ & $+8.82$\\
$h=16$ & 16 & 16 & 16 & 16 & $+16.67$ & $+3.22$ & $+15.38$\\
$h=32$ & 16 & 16 & 16 & 16 & $+12.61$ & $-2.06$ & $+16.05$\\
\midrule
Pooled $h\in\{8,16,32\}$ & 48 & 48 & 48 & 48 & $+15.21$ & $+0.74$ & $+13.42$\\
\bottomrule
\end{tabular}
\end{table}

\section{Variation across generations}\label{app:variation}

\begin{figure}[!ht]
\centering
\includegraphics[width=.96\textwidth]{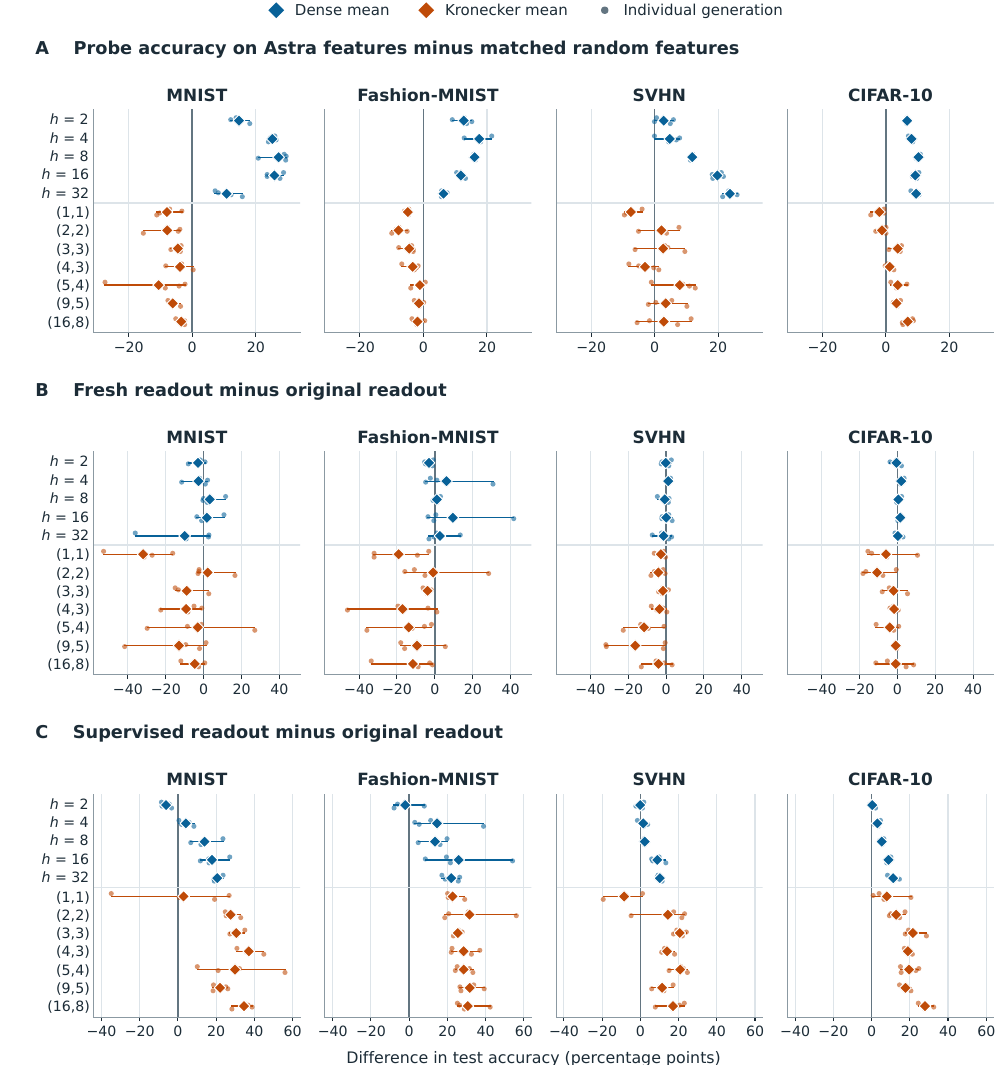}
\caption{\textbf{Call-level dispersion across all 192 multi-turn generations.} Small circles plot individual generations, horizontal segments span the four rounds per configuration, and diamonds mark four-round configuration means across common-probe feature gains (Panel~A), zero-shot readout rewrites (Panel~B), and label-fitted prescribed readouts (Panel~C).}
\label{fig:variation}
\end{figure}

Each replication round collects one fresh multi-turn classifier and one fresh standalone readout across all $48$ configurations, evaluated against shared test splits, trained references, and random control pools. Tables~\ref{tab:rounds} and~\ref{tab:robust} show that the qualitative direction of every primary finding holds across rounds and completion filters, while numerical magnitudes shift modestly on subsets (for example, dense $N-O$ fluctuates in sign around zero across rounds from $-0.53$ to $+1.47$ points, and Kronecker $\Delta_P$ moves from $-1.62$ points across all $112$ trials to $-2.79$ points on the $78$ doubly complete pairs). Across the four rounds of each configuration, accuracy changes after readout rewriting ($N-O$) vary more widely than probe accuracies (median within-configuration SD of $2.76$ and $9.03$ points for $N-O$ in dense and Kronecker networks, versus $1.50$ and $2.09$ points for single probe scores; Figure~\ref{fig:variation}); because each round supplies a different generated first layer with one fresh readout per layer, this dispersion combines variation across features and both readouts rather than repeated rewrites on a single layer.

\begin{table}[!ht]
\centering
\caption{\textbf{Stability of family-level contrasts across the four generation rounds.} Columns 3--5 report common-probe advantages over each control; Columns 6--8 report readout differences in the prescribed int8 format (all in percentage points).}
\label{tab:rounds}
\small
\begin{tabular}{@{}lrrrrrrr@{}}
\toprule
Family & Round & Random & Smooth & Transfer & $N-O$ & $S-O$ & $S-N$\\
\midrule
Dense & 1 & $+13.54$ & $+8.94$ & $+9.80$ & $-0.53$ & $+9.17$ & $+9.70$\\
Dense & 2 & $+13.35$ & $+8.76$ & $+9.79$ & $-0.08$ & $+7.10$ & $+7.18$\\
Dense & 3 & $+13.80$ & $+9.21$ & $+10.35$ & $+0.93$ & $+8.67$ & $+7.73$\\
Dense & 4 & $+14.33$ & $+9.74$ & $+10.58$ & $+1.47$ & $+10.37$ & $+8.90$\\
\midrule
Kronecker & 1 & $-2.02$ & -- & $+12.88$ & $-8.97$ & $+18.82$ & $+27.80$\\
Kronecker & 2 & $-1.29$ & -- & $+13.42$ & $-7.68$ & $+22.65$ & $+30.33$\\
Kronecker & 3 & $-2.35$ & -- & $+14.30$ & $-8.48$ & $+21.00$ & $+29.49$\\
Kronecker & 4 & $-0.82$ & -- & $+12.32$ & $-5.45$ & $+23.39$ & $+28.84$\\
\bottomrule
\end{tabular}
\end{table}

\begin{table}[!ht]
\centering
\caption{\textbf{Sensitivity to structural completion filtering.} Rows pool all multi-turn trials, trials with a complete original classifier, or trials where both the original classifier and fresh readout completed (percentage points).}
\label{tab:robust}
\small
\begin{tabular}{@{}llrrrrr@{}}
\toprule
Family & Retained trials & Count & $\Delta_P$ & $N-O$ & $S-O$ & $S-N$\\
\midrule
Dense & All & 80 & $+13.75$ & $+0.45$ & $+8.83$ & $+8.38$\\
Dense & Original complete & 72 & $+13.24$ & $+0.62$ & $+8.38$ & $+7.76$\\
Dense & Both complete & 71 & $+13.21$ & $+0.75$ & $+8.23$ & $+7.47$\\
\midrule
Kronecker & All & 112 & $-1.62$ & $-7.65$ & $+21.47$ & $+29.11$\\
Kronecker & Original complete & 80 & $-2.70$ & $-8.28$ & $+20.85$ & $+29.12$\\
Kronecker & Both complete & 78 & $-2.79$ & $-8.30$ & $+20.75$ & $+29.05$\\
\bottomrule
\end{tabular}
\end{table}

\paragraph{Verification archive.}
The accompanying numerical supplement links every configuration to its exact prompts, trained reference tensors, four single-response and four multi-turn transcripts, and four standalone readout transcripts (stripped of account metadata). Deterministic audit scripts recompute structural completion, row-width profiles, token lengths, lossless reference compaction, decoded first-layer identity across readout prompts, test accuracies from archived predictions and packed correctness masks, every generated table block in this manuscript, and the primary quantitative assertions in \texttt{audit/claims.py}.

\clearpage

\clearpage
\section{Generation results by configuration}\label{app:all}
Tables~\ref{tab:gray} and~\ref{tab:color} report per-configuration reference lengths and four-round generation summaries across all $48$ configurations ($C$ counts structurally complete submissions out of four; accuracy means include zero-padded incomplete outputs).

\begin{table}[!ht]
\centering
\caption{\textbf{End-to-end classifiers on MNIST and Fashion-MNIST.} Test accuracy (\%) with sample SD across four attempts per schedule.}
\label{tab:gray}
\small\setlength{\tabcolsep}{3.4pt}
\begin{tabular}{@{}lrrrrrrrr@{}}
\toprule
& \multicolumn{3}{c}{Reference} & \multicolumn{2}{c}{Single response} & \multicolumn{3}{c}{Multi-turn}\\
\cmidrule(lr){2-4}\cmidrule(lr){5-6}\cmidrule(l){7-9}
Setting & Integers & Tokens & Acc. & $C$ & Accuracy & Turns & $C$ & Accuracy\\
\midrule
\multicolumn{9}{@{}l}{\textbf{MNIST}}\\
$h=2$ & 1,600 & 3,325 & 67.33 & 4 & $35.9\,{\scriptstyle\pm}\,4.9$ & 2 & 4 & $41.6\,{\scriptstyle\pm}\,3.0$\\
$h=4$ & 3,190 & 6,516 & 83.22 & 4 & $40.2\,{\scriptstyle\pm}\,3.6$ & 2 & 3 & $47.7\,{\scriptstyle\pm}\,4.7$\\
$h=8$ & 6,370 & 12,901 & 91.88 & 3 & $47.3\,{\scriptstyle\pm}\,4.3$ & 2 & 4 & $50.2\,{\scriptstyle\pm}\,5.3$\\
$h=16$ & 12,730 & 25,669 & 94.96 & 2 & $48.6\,{\scriptstyle\pm}\,20.6$ & 2 & 2 & $58.8\,{\scriptstyle\pm}\,4.8$\\
$h=32$ & 25,450 & 51,205 & 97.04 & 0 & $24.7\,{\scriptstyle\pm}\,11.4$ & 3 & 3 & $54.4\,{\scriptstyle\pm}\,5.7$\\
\midrule
$(1,1)$ & 2,154 & 4,840 & 94.37 & 4 & $35.2\,{\scriptstyle\pm}\,14.3$ & 2 & 4 & $57.8\,{\scriptstyle\pm}\,4.8$\\
$(2,2)$ & 4,170 & 9,298 & 97.17 & 3 & $54.9\,{\scriptstyle\pm}\,4.6$ & 2 & 4 & $54.8\,{\scriptstyle\pm}\,9.4$\\
$(3,3)$ & 6,186 & 13,756 & 97.00 & 3 & $49.3\,{\scriptstyle\pm}\,10.1$ & 2 & 4 & $55.4\,{\scriptstyle\pm}\,3.5$\\
$(4,3)$ & 7,978 & 17,724 & 97.18 & 2 & $55.6\,{\scriptstyle\pm}\,5.8$ & 2 & 3 & $48.2\,{\scriptstyle\pm}\,7.1$\\
$(5,4)$ & 9,994 & 22,182 & 97.40 & 2 & $49.6\,{\scriptstyle\pm}\,8.7$ & 2 & 3 & $47.8\,{\scriptstyle\pm}\,17.6$\\
$(9,5)$ & 17,386 & 38,544 & 97.78 & 1 & $61.9\,{\scriptstyle\pm}\,0.6$ & 3 & 4 & $61.4\,{\scriptstyle\pm}\,5.3$\\
$(16,8)$ & 30,602 & 67,790 & 98.08 & 0 & $54.6\,{\scriptstyle\pm}\,6.7$ & 4 & 3 & $54.1\,{\scriptstyle\pm}\,5.1$\\
\midrule
\multicolumn{9}{@{}l}{\textbf{Fashion-MNIST}}\\
$h=2$ & 1,600 & 3,325 & 67.97 & 4 & $38.6\,{\scriptstyle\pm}\,5.1$ & 2 & 4 & $38.9\,{\scriptstyle\pm}\,5.1$\\
$h=4$ & 3,190 & 6,517 & 79.50 & 3 & $32.7\,{\scriptstyle\pm}\,15.5$ & 2 & 4 & $35.7\,{\scriptstyle\pm}\,16.0$\\
$h=8$ & 6,370 & 12,901 & 84.43 & 4 & $34.1\,{\scriptstyle\pm}\,17.4$ & 2 & 4 & $47.3\,{\scriptstyle\pm}\,6.6$\\
$h=16$ & 12,730 & 25,668 & 86.12 & 4 & $38.2\,{\scriptstyle\pm}\,7.6$ & 2 & 3 & $42.6\,{\scriptstyle\pm}\,19.7$\\
$h=32$ & 25,450 & 51,205 & 87.06 & 0 & $34.7\,{\scriptstyle\pm}\,16.7$ & 3 & 3 & $50.8\,{\scriptstyle\pm}\,4.4$\\
\midrule
$(1,1)$ & 2,154 & 4,840 & 83.97 & 4 & $46.0\,{\scriptstyle\pm}\,6.9$ & 2 & 4 & $48.8\,{\scriptstyle\pm}\,4.6$\\
$(2,2)$ & 4,170 & 9,298 & 86.06 & 2 & $33.8\,{\scriptstyle\pm}\,9.0$ & 2 & 3 & $42.7\,{\scriptstyle\pm}\,16.1$\\
$(3,3)$ & 6,186 & 13,756 & 86.73 & 4 & $40.5\,{\scriptstyle\pm}\,9.1$ & 2 & 4 & $51.4\,{\scriptstyle\pm}\,2.5$\\
$(4,3)$ & 7,978 & 17,724 & 87.10 & 3 & $31.8\,{\scriptstyle\pm}\,14.6$ & 2 & 3 & $49.3\,{\scriptstyle\pm}\,6.3$\\
$(5,4)$ & 9,994 & 22,182 & 87.63 & 4 & $33.6\,{\scriptstyle\pm}\,21.7$ & 2 & 2 & $51.4\,{\scriptstyle\pm}\,5.1$\\
$(9,5)$ & 17,386 & 38,544 & 88.15 & 1 & $34.4\,{\scriptstyle\pm}\,17.1$ & 3 & 4 & $48.7\,{\scriptstyle\pm}\,6.3$\\
$(16,8)$ & 30,602 & 67,790 & 88.69 & 0 & $42.9\,{\scriptstyle\pm}\,3.5$ & 4 & 3 & $50.8\,{\scriptstyle\pm}\,8.4$\\
\bottomrule
\end{tabular}
\end{table}
\clearpage

\begin{table}[!ht]
\centering
\caption{\textbf{End-to-end classifiers on SVHN and CIFAR-10.} Test accuracy (\%) with sample SD across four attempts per schedule.}
\label{tab:color}
\small\setlength{\tabcolsep}{3.4pt}
\begin{tabular}{@{}lrrrrrrrr@{}}
\toprule
& \multicolumn{3}{c}{Reference} & \multicolumn{2}{c}{Single response} & \multicolumn{3}{c}{Multi-turn}\\
\cmidrule(lr){2-4}\cmidrule(lr){5-6}\cmidrule(l){7-9}
Setting & Integers & Tokens & Acc. & $C$ & Accuracy & Turns & $C$ & Accuracy\\
\midrule
\multicolumn{9}{@{}l}{\textbf{SVHN}}\\
$h=2$ & 6,176 & 12,477 & 27.07 & 4 & $23.9\,{\scriptstyle\pm}\,2.5$ & 2 & 4 & $22.6\,{\scriptstyle\pm}\,3.3$\\
$h=4$ & 12,342 & 24,821 & 36.27 & 4 & $25.2\,{\scriptstyle\pm}\,2.1$ & 2 & 4 & $22.8\,{\scriptstyle\pm}\,1.7$\\
$h=8$ & 24,674 & 49,508 & 51.44 & 0 & $25.1\,{\scriptstyle\pm}\,4.6$ & 3 & 4 & $29.5\,{\scriptstyle\pm}\,0.5$\\
$h=16$ & 49,338 & 98,885 & 68.09 & 0 & $25.3\,{\scriptstyle\pm}\,0.7$ & 6 & 3 & $31.6\,{\scriptstyle\pm}\,4.3$\\
$h=32$ & 98,666 & 197,637 & 77.36 & 0 & $21.9\,{\scriptstyle\pm}\,4.1$ & 8 & 3 & $37.0\,{\scriptstyle\pm}\,2.4$\\
\midrule
$(1,1)$ & 4,458 & 9,448 & 58.83 & 1 & $25.8\,{\scriptstyle\pm}\,5.2$ & 2 & 3 & $31.1\,{\scriptstyle\pm}\,3.3$\\
$(2,2)$ & 8,778 & 18,514 & 80.74 & 2 & $27.0\,{\scriptstyle\pm}\,1.9$ & 2 & 3 & $29.6\,{\scriptstyle\pm}\,3.3$\\
$(3,3)$ & 13,098 & 27,580 & 84.04 & 0 & $35.3\,{\scriptstyle\pm}\,6.8$ & 2 & 3 & $33.0\,{\scriptstyle\pm}\,3.2$\\
$(4,3)$ & 17,194 & 36,155 & 83.86 & 0 & $27.6\,{\scriptstyle\pm}\,5.2$ & 2 & 2 & $37.6\,{\scriptstyle\pm}\,4.4$\\
$(5,4)$ & 21,514 & 45,222 & 84.30 & 0 & $40.7\,{\scriptstyle\pm}\,6.4$ & 3 & 2 & $43.2\,{\scriptstyle\pm}\,6.9$\\
$(9,5)$ & 38,122 & 80,016 & 84.85 & 0 & $28.8\,{\scriptstyle\pm}\,13.0$ & 5 & 1 & $48.4\,{\scriptstyle\pm}\,3.3$\\
$(16,8)$ & 67,466 & 141,518 & 85.39 & 0 & $37.3\,{\scriptstyle\pm}\,3.2$ & 8 & 4 & $44.7\,{\scriptstyle\pm}\,5.6$\\
\midrule
\multicolumn{9}{@{}l}{\textbf{CIFAR-10}}\\
$h=2$ & 6,176 & 12,477 & 25.95 & 4 & $17.3\,{\scriptstyle\pm}\,4.9$ & 2 & 4 & $21.0\,{\scriptstyle\pm}\,1.5$\\
$h=4$ & 12,342 & 24,821 & 33.36 & 3 & $20.6\,{\scriptstyle\pm}\,2.6$ & 2 & 4 & $22.3\,{\scriptstyle\pm}\,1.9$\\
$h=8$ & 24,674 & 49,509 & 40.64 & 0 & $21.3\,{\scriptstyle\pm}\,3.4$ & 3 & 4 & $25.8\,{\scriptstyle\pm}\,1.0$\\
$h=16$ & 49,338 & 98,885 & 46.24 & 0 & $20.3\,{\scriptstyle\pm}\,1.5$ & 6 & 4 & $25.5\,{\scriptstyle\pm}\,0.6$\\
$h=32$ & 98,666 & 197,637 & 49.86 & 0 & $20.6\,{\scriptstyle\pm}\,4.4$ & 8 & 4 & $27.2\,{\scriptstyle\pm}\,1.6$\\
\midrule
$(1,1)$ & 4,458 & 9,448 & 44.84 & 2 & $14.7\,{\scriptstyle\pm}\,5.2$ & 2 & 4 & $24.3\,{\scriptstyle\pm}\,5.5$\\
$(2,2)$ & 8,778 & 18,514 & 52.68 & 1 & $21.2\,{\scriptstyle\pm}\,5.3$ & 2 & 2 & $26.4\,{\scriptstyle\pm}\,1.9$\\
$(3,3)$ & 13,098 & 27,580 & 54.99 & 0 & $17.7\,{\scriptstyle\pm}\,3.2$ & 2 & 3 & $23.1\,{\scriptstyle\pm}\,3.8$\\
$(4,3)$ & 17,194 & 36,156 & 54.69 & 0 & $21.6\,{\scriptstyle\pm}\,6.6$ & 2 & 2 & $24.7\,{\scriptstyle\pm}\,2.2$\\
$(5,4)$ & 21,514 & 45,222 & 55.41 & 0 & $20.2\,{\scriptstyle\pm}\,6.0$ & 3 & 1 & $26.1\,{\scriptstyle\pm}\,4.7$\\
$(9,5)$ & 38,122 & 80,016 & 55.56 & 0 & $21.6\,{\scriptstyle\pm}\,8.6$ & 5 & 1 & $28.7\,{\scriptstyle\pm}\,2.2$\\
$(16,8)$ & 67,466 & 141,518 & 54.73 & 0 & $25.2\,{\scriptstyle\pm}\,2.8$ & 8 & 1 & $23.0\,{\scriptstyle\pm}\,4.6$\\
\bottomrule
\end{tabular}
\end{table}
\clearpage
\section{Layer comparisons by configuration}\label{app:cells}
Tables~\ref{tab:graylayer} and~\ref{tab:colorlayer} report four-round multi-turn probe accuracies and paired readout differences for every configuration (\emph{Other} evaluates the paired benchmark's generated first layer under a target-fitted linear probe).

\begin{table}[!ht]
\centering
\caption{\textbf{Frozen-layer and readout diagnostics on MNIST and Fashion-MNIST.} Probe accuracies are in percent; $\Delta_P$, $N-O$, and $S-O$ are in percentage points (-- indicates that spatial smoothing applies only to dense layers).}
\label{tab:graylayer}
\small\setlength{\tabcolsep}{3.4pt}
\begin{tabular}{@{}lrrrrrrr@{}}
\toprule
Setting & Astra & Random & Smooth & Other & $\Delta_P$ & $N-O$ & $S-O$\\
\midrule
\multicolumn{8}{@{}l}{\textbf{MNIST}}\\
$h=2$ & $35.4\,{\scriptstyle\pm}\,2.5$ & 20.64 & 23.90 & 24.58 & $+14.73$ & $-3.0\,{\scriptstyle\pm}\,3.7$ & $-6.2\,{\scriptstyle\pm}\,2.7$\\
$h=4$ & $51.9\,{\scriptstyle\pm}\,1.2$ & 26.70 & 32.46 & 37.22 & $+25.24$ & $-2.7\,{\scriptstyle\pm}\,6.2$ & $4.2\,{\scriptstyle\pm}\,3.6$\\
$h=8$ & $64.2\,{\scriptstyle\pm}\,4.3$ & 37.04 & 46.66 & 51.75 & $+27.20$ & $3.3\,{\scriptstyle\pm}\,5.7$ & $14.0\,{\scriptstyle\pm}\,7.0$\\
$h=16$ & $76.7\,{\scriptstyle\pm}\,2.7$ & 50.84 & 64.37 & 65.81 & $+25.90$ & $1.7\,{\scriptstyle\pm}\,6.3$ & $17.8\,{\scriptstyle\pm}\,6.6$\\
$h=32$ & $75.3\,{\scriptstyle\pm}\,3.9$ & 64.42 & 76.79 & 76.53 & $+10.86$ & $-10.0\,{\scriptstyle\pm}\,18.3$ & $20.6\,{\scriptstyle\pm}\,2.2$\\
\midrule
$(1,1)$ & $85.6\,{\scriptstyle\pm}\,3.6$ & 93.57 & -- & 87.74 & $-7.94$ & $-31.9\,{\scriptstyle\pm}\,15.3$ & $3.0\,{\scriptstyle\pm}\,27.5$\\
$(2,2)$ & $86.4\,{\scriptstyle\pm}\,5.3$ & 94.29 & -- & 87.38 & $-7.85$ & $2.2\,{\scriptstyle\pm}\,9.6$ & $27.6\,{\scriptstyle\pm}\,3.7$\\
$(3,3)$ & $89.9\,{\scriptstyle\pm}\,1.5$ & 94.46 & -- & 74.30 & $-4.52$ & $-8.9\,{\scriptstyle\pm}\,8.0$ & $30.6\,{\scriptstyle\pm}\,3.3$\\
$(4,3)$ & $90.7\,{\scriptstyle\pm}\,3.5$ & 94.51 & -- & 88.91 & $-3.84$ & $-9.2\,{\scriptstyle\pm}\,9.4$ & $37.1\,{\scriptstyle\pm}\,5.8$\\
$(5,4)$ & $84.0\,{\scriptstyle\pm}\,11.5$ & 94.56 & -- & 90.35 & $-10.58$ & $-3.1\,{\scriptstyle\pm}\,23.5$ & $29.9\,{\scriptstyle\pm}\,19.6$\\
$(9,5)$ & $88.4\,{\scriptstyle\pm}\,1.7$ & 94.54 & -- & 93.02 & $-6.15$ & $-13.0\,{\scriptstyle\pm}\,19.6$ & $22.1\,{\scriptstyle\pm}\,4.1$\\
$(16,8)$ & $91.1\,{\scriptstyle\pm}\,1.3$ & 94.55 & -- & 90.36 & $-3.45$ & $-4.7\,{\scriptstyle\pm}\,5.4$ & $34.6\,{\scriptstyle\pm}\,4.6$\\
\midrule
\multicolumn{8}{@{}l}{\textbf{Fashion-MNIST}}\\
$h=2$ & $35.6\,{\scriptstyle\pm}\,2.6$ & 22.90 & 26.66 & 31.94 & $+12.69$ & $-3.1\,{\scriptstyle\pm}\,2.4$ & $-2.0\,{\scriptstyle\pm}\,7.1$\\
$h=4$ & $50.3\,{\scriptstyle\pm}\,3.6$ & 32.71 & 39.66 & 46.26 & $+17.58$ & $6.1\,{\scriptstyle\pm}\,16.6$ & $14.6\,{\scriptstyle\pm}\,16.6$\\
$h=8$ & $60.9\,{\scriptstyle\pm}\,0.5$ & 44.76 & 53.75 & 57.63 & $+16.10$ & $1.1\,{\scriptstyle\pm}\,1.6$ & $13.6\,{\scriptstyle\pm}\,6.4$\\
$h=16$ & $68.6\,{\scriptstyle\pm}\,1.1$ & 56.77 & 64.66 & 62.52 & $+11.79$ & $9.5\,{\scriptstyle\pm}\,21.5$ & $25.9\,{\scriptstyle\pm}\,19.7$\\
$h=32$ & $72.9\,{\scriptstyle\pm}\,0.8$ & 66.57 & 71.87 & 50.64 & $+6.31$ & $2.7\,{\scriptstyle\pm}\,7.3$ & $22.1\,{\scriptstyle\pm}\,4.7$\\
\midrule
$(1,1)$ & $79.5\,{\scriptstyle\pm}\,0.7$ & 84.45 & -- & 60.73 & $-4.93$ & $-19.1\,{\scriptstyle\pm}\,15.1$ & $22.7\,{\scriptstyle\pm}\,4.3$\\
$(2,2)$ & $77.0\,{\scriptstyle\pm}\,2.1$ & 84.84 & -- & 35.11 & $-7.85$ & $-0.9\,{\scriptstyle\pm}\,20.0$ & $31.6\,{\scriptstyle\pm}\,17.2$\\
$(3,3)$ & $80.4\,{\scriptstyle\pm}\,2.2$ & 84.89 & -- & 63.81 & $-4.48$ & $-3.8\,{\scriptstyle\pm}\,1.8$ & $25.5\,{\scriptstyle\pm}\,1.9$\\
$(4,3)$ & $81.5\,{\scriptstyle\pm}\,2.3$ & 84.87 & -- & 45.33 & $-3.40$ & $-17.0\,{\scriptstyle\pm}\,21.3$ & $28.5\,{\scriptstyle\pm}\,7.5$\\
$(5,4)$ & $83.7\,{\scriptstyle\pm}\,2.0$ & 84.87 & -- & 55.67 & $-1.13$ & $-13.8\,{\scriptstyle\pm}\,15.3$ & $28.6\,{\scriptstyle\pm}\,4.6$\\
$(9,5)$ & $83.5\,{\scriptstyle\pm}\,1.2$ & 84.96 & -- & 58.04 & $-1.41$ & $-9.4\,{\scriptstyle\pm}\,10.6$ & $31.7\,{\scriptstyle\pm}\,6.0$\\
$(16,8)$ & $83.0\,{\scriptstyle\pm}\,1.7$ & 84.86 & -- & 56.99 & $-1.86$ & $-11.6\,{\scriptstyle\pm}\,15.0$ & $30.7\,{\scriptstyle\pm}\,7.9$\\
\bottomrule
\end{tabular}
\end{table}
\clearpage

\begin{table}[!ht]
\centering
\caption{\textbf{Frozen-layer and readout diagnostics on SVHN and CIFAR-10.} Probe accuracies are in percent; $\Delta_P$, $N-O$, and $S-O$ are in percentage points (-- indicates that spatial smoothing applies only to dense layers).}
\label{tab:colorlayer}
\small\setlength{\tabcolsep}{3.4pt}
\begin{tabular}{@{}lrrrrrrr@{}}
\toprule
Setting & Astra & Random & Smooth & Other & $\Delta_P$ & $N-O$ & $S-O$\\
\midrule
\multicolumn{8}{@{}l}{\textbf{SVHN}}\\
$h=2$ & $22.5\,{\scriptstyle\pm}\,3.0$ & 19.65 & 19.67 & 19.62 & $+2.84$ & $-0.1\,{\scriptstyle\pm}\,2.7$ & $-0.1\,{\scriptstyle\pm}\,1.9$\\
$h=4$ & $24.4\,{\scriptstyle\pm}\,3.5$ & 19.66 & 19.73 & 19.66 & $+4.76$ & $1.2\,{\scriptstyle\pm}\,0.8$ & $1.6\,{\scriptstyle\pm}\,2.3$\\
$h=8$ & $31.8\,{\scriptstyle\pm}\,0.4$ & 19.96 & 20.10 & 20.10 & $+11.84$ & $-0.7\,{\scriptstyle\pm}\,2.8$ & $2.3\,{\scriptstyle\pm}\,0.3$\\
$h=16$ & $40.6\,{\scriptstyle\pm}\,1.8$ & 20.80 & 21.12 & 24.04 & $+19.76$ & $0.1\,{\scriptstyle\pm}\,2.7$ & $8.9\,{\scriptstyle\pm}\,3.4$\\
$h=32$ & $47.2\,{\scriptstyle\pm}\,1.9$ & 23.46 & 23.94 & 26.76 & $+23.71$ & $-1.3\,{\scriptstyle\pm}\,4.5$ & $10.2\,{\scriptstyle\pm}\,1.4$\\
\midrule
$(1,1)$ & $48.1\,{\scriptstyle\pm}\,2.5$ & 55.60 & -- & 35.87 & $-7.48$ & $-2.8\,{\scriptstyle\pm}\,2.6$ & $-8.5\,{\scriptstyle\pm}\,8.4$\\
$(2,2)$ & $61.4\,{\scriptstyle\pm}\,5.3$ & 59.23 & -- & 41.54 & $+2.13$ & $-4.0\,{\scriptstyle\pm}\,3.6$ & $14.4\,{\scriptstyle\pm}\,13.0$\\
$(3,3)$ & $62.6\,{\scriptstyle\pm}\,6.5$ & 59.95 & -- & 62.34 & $+2.68$ & $-1.6\,{\scriptstyle\pm}\,2.1$ & $20.6\,{\scriptstyle\pm}\,3.0$\\
$(4,3)$ & $57.3\,{\scriptstyle\pm}\,4.3$ & 60.29 & -- & 55.68 & $-3.03$ & $-3.5\,{\scriptstyle\pm}\,3.6$ & $14.0\,{\scriptstyle\pm}\,2.9$\\
$(5,4)$ & $68.0\,{\scriptstyle\pm}\,6.2$ & 60.09 & -- & 60.64 & $+7.89$ & $-11.6\,{\scriptstyle\pm}\,8.9$ & $20.9\,{\scriptstyle\pm}\,4.1$\\
$(9,5)$ & $63.6\,{\scriptstyle\pm}\,5.4$ & 60.12 & -- & 60.57 & $+3.47$ & $-16.3\,{\scriptstyle\pm}\,17.7$ & $11.4\,{\scriptstyle\pm}\,4.7$\\
$(16,8)$ & $62.9\,{\scriptstyle\pm}\,7.8$ & 60.01 & -- & 67.14 & $+2.88$ & $-4.0\,{\scriptstyle\pm}\,7.0$ & $17.1\,{\scriptstyle\pm}\,6.7$\\
\midrule
\multicolumn{8}{@{}l}{\textbf{CIFAR-10}}\\
$h=2$ & $21.4\,{\scriptstyle\pm}\,0.2$ & 14.69 & 15.98 & 12.66 & $+6.69$ & $-0.4\,{\scriptstyle\pm}\,2.5$ & $0.3\,{\scriptstyle\pm}\,1.3$\\
$h=4$ & $25.5\,{\scriptstyle\pm}\,0.7$ & 17.45 & 19.51 & 15.67 & $+8.05$ & $2.1\,{\scriptstyle\pm}\,1.0$ & $3.1\,{\scriptstyle\pm}\,1.3$\\
$h=8$ & $31.3\,{\scriptstyle\pm}\,0.6$ & 21.05 & 23.73 & 16.54 & $+10.26$ & $0.6\,{\scriptstyle\pm}\,1.2$ & $5.4\,{\scriptstyle\pm}\,0.9$\\
$h=16$ & $34.2\,{\scriptstyle\pm}\,1.0$ & 25.00 & 28.51 & 20.71 & $+9.24$ & $1.6\,{\scriptstyle\pm}\,0.9$ & $8.8\,{\scriptstyle\pm}\,0.9$\\
$h=32$ & $38.7\,{\scriptstyle\pm}\,1.2$ & 29.14 & 32.97 & 26.15 & $+9.54$ & $0.3\,{\scriptstyle\pm}\,1.9$ & $11.3\,{\scriptstyle\pm}\,2.6$\\
\midrule
$(1,1)$ & $43.8\,{\scriptstyle\pm}\,2.0$ & 45.89 & -- & 30.83 & $-2.07$ & $-6.0\,{\scriptstyle\pm}\,11.9$ & $8.0\,{\scriptstyle\pm}\,8.7$\\
$(2,2)$ & $45.4\,{\scriptstyle\pm}\,1.6$ & 46.66 & -- & 32.26 & $-1.23$ & $-10.7\,{\scriptstyle\pm}\,8.2$ & $12.9\,{\scriptstyle\pm}\,3.9$\\
$(3,3)$ & $50.5\,{\scriptstyle\pm}\,1.9$ & 46.72 & -- & 29.53 & $+3.73$ & $-2.0\,{\scriptstyle\pm}\,5.7$ & $21.7\,{\scriptstyle\pm}\,4.9$\\
$(4,3)$ & $47.9\,{\scriptstyle\pm}\,1.2$ & 46.72 & -- & 22.69 & $+1.18$ & $-1.7\,{\scriptstyle\pm}\,1.8$ & $19.0\,{\scriptstyle\pm}\,1.7$\\
$(5,4)$ & $50.3\,{\scriptstyle\pm}\,2.1$ & 46.61 & -- & 35.75 & $+3.70$ & $-4.0\,{\scriptstyle\pm}\,5.1$ & $19.6\,{\scriptstyle\pm}\,5.0$\\
$(9,5)$ & $49.8\,{\scriptstyle\pm}\,1.0$ & 46.44 & -- & 28.01 & $+3.36$ & $-0.8\,{\scriptstyle\pm}\,0.5$ & $17.7\,{\scriptstyle\pm}\,2.5$\\
$(16,8)$ & $53.3\,{\scriptstyle\pm}\,1.9$ & 46.40 & -- & 28.65 & $+6.89$ & $-0.8\,{\scriptstyle\pm}\,9.1$ & $28.0\,{\scriptstyle\pm}\,3.4$\\
\bottomrule
\end{tabular}
\end{table}

\clearpage
\section{Visual gallery of decoded first-layer filters}\label{app:gallery}

\begin{figure}[!ht]
\centering
\includegraphics[width=.98\textwidth]{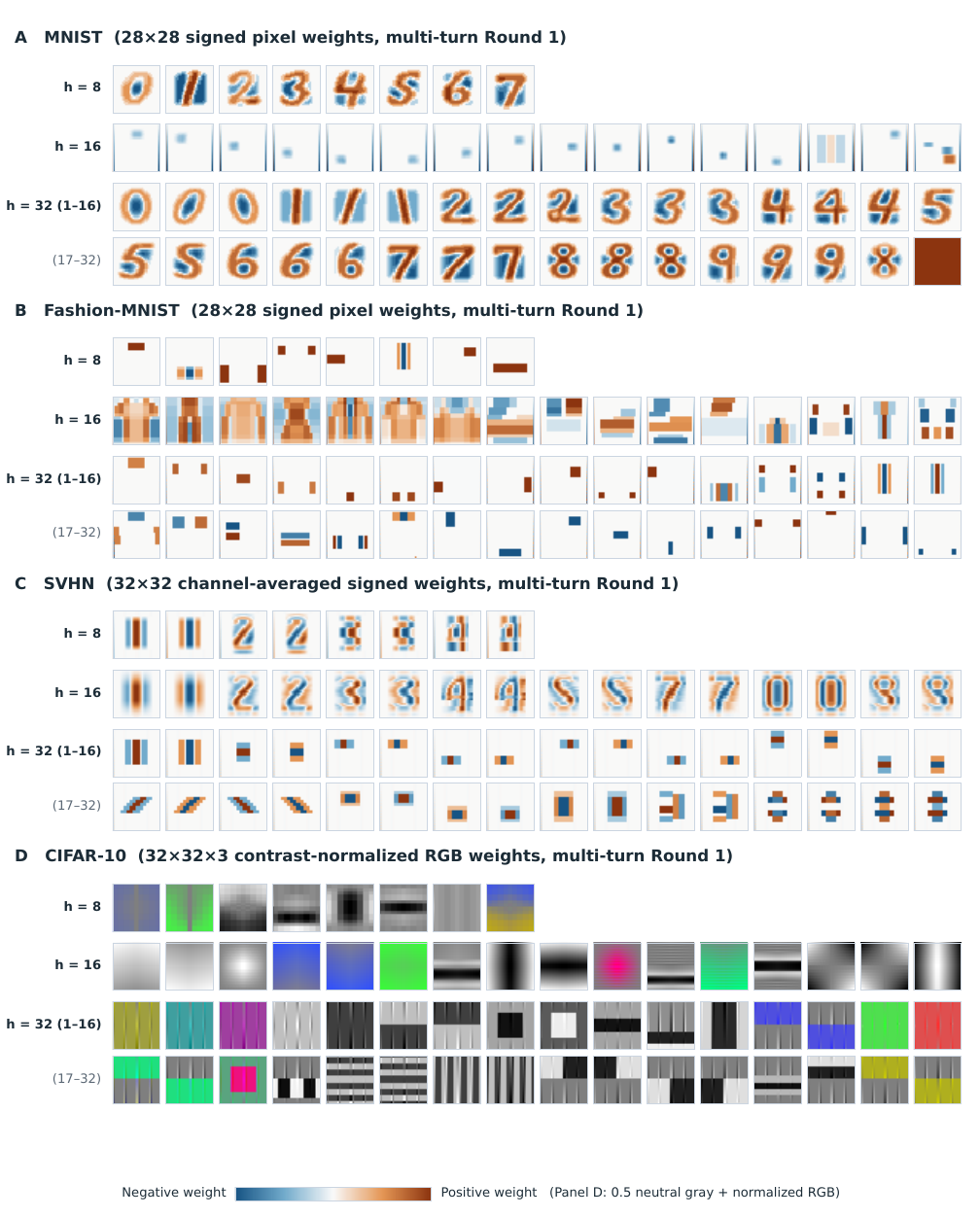}
\caption{\textbf{Actual decoded dense first-layer filters ($W_1$) across all four benchmarks and widths $h\in\{8,16,32\}$ (multi-turn Round~1).} Panels~A and~B plot $28\times 28$ signed weights scaled symmetrically per unit. Panel~C averages signed weights across the three $32\times 32$ RGB channels on SVHN. Panel~D renders $32\times 32\times 3$ CIFAR-10 weights in symmetric contrast-normalized RGB centered at $0.5$ neutral gray.}
\label{fig:gallery_dense}
\end{figure}

\begin{figure}[!ht]
\centering
\includegraphics[width=.98\textwidth]{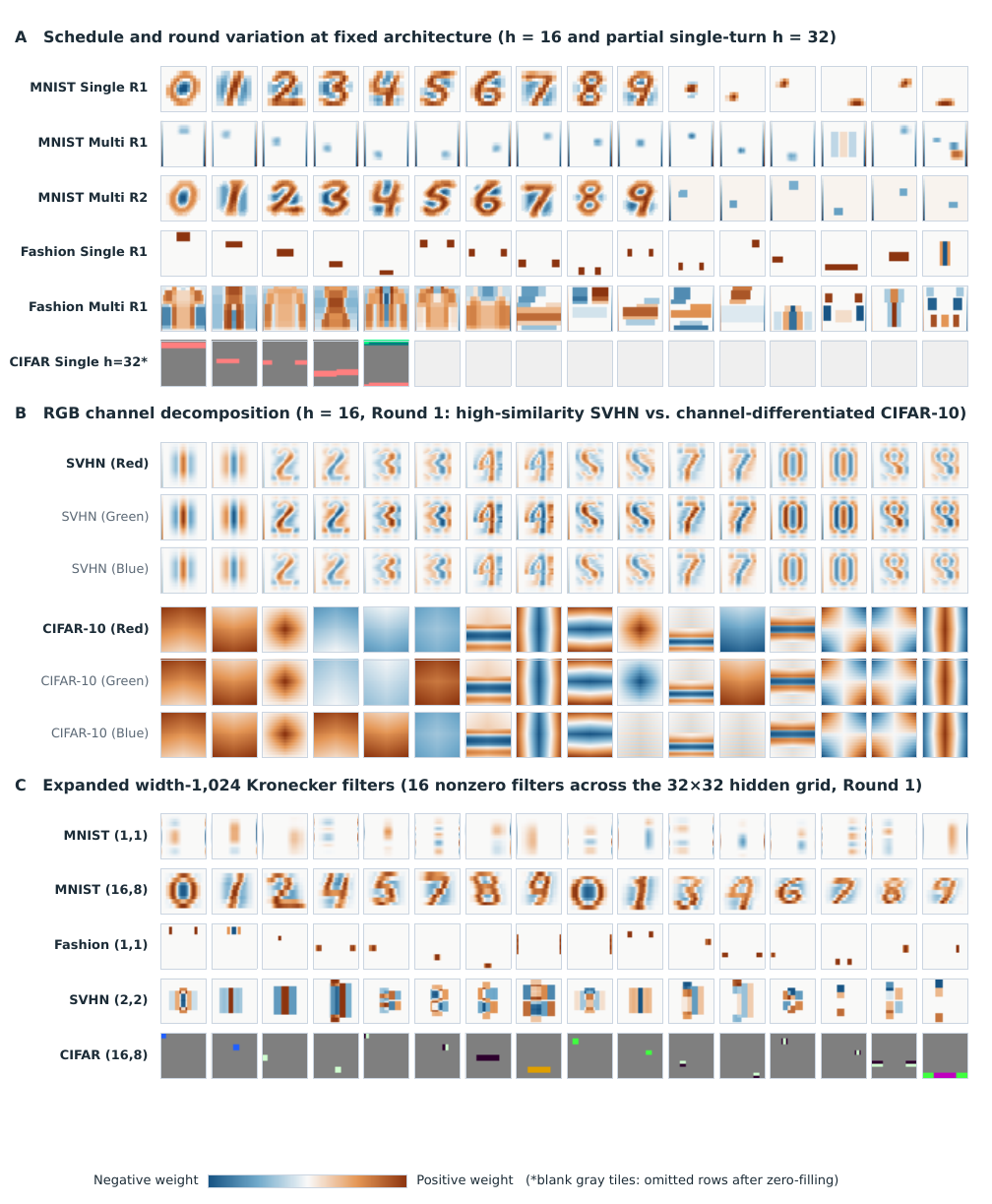}
\caption{\textbf{Decoded first-layer filters across schedules, RGB channels, and Kronecker factorizations.} \textbf{(A)} Single-response versus multi-turn and round-to-round strategy shifts at $h=16$, plus the first $16$ units of single-response CIFAR-10 $h=32$ after zero-filling partial and omitted first-layer rows. \textbf{(B)} Per-channel signed weights ($h=16$, multi-turn Round~1, scaled jointly across each unit's three channels), contrasting high-similarity SVHN channels against channel-differentiated CIFAR-10 filters. \textbf{(C)} Sixteen nonzero filters sampled evenly across expanded $1{,}024$-unit Kronecker layers.}
\label{fig:gallery_conditions}
\end{figure}

Every generated filter map in this paper (aside from the Gaussian and smoothed-noise baseline rows in Figure~\ref{fig:filters}) and in Figures~\ref{fig:gallery_dense} and~\ref{fig:gallery_conditions} plots actual decoded first-layer weights emitted as integers by GPT-6.3 Astra from symbolic task prompts alone (directly for dense $W_1$, and after deterministic expansion $W_1=\sum_{i=1}^{K_1}A_i\otimes B_i$ for Kronecker layers), including zero-padding repair on malformed rows (such as two rows of multi-turn Round~1 Fashion-MNIST $h=32$). Inspecting these decoded tensors across benchmarks, widths, schedules, RGB channels, and Kronecker factor counts clarifies how Astra adapts its weight patterns to architectural constraints:

\begin{itemize}
\setlength{\itemsep}{2pt}\setlength{\parskip}{0pt}
\item \textbf{Width-dependent template allocation in dense layers (Figure~\ref{fig:gallery_dense}).} On MNIST, width $h=8$ writes digits zero through seven, whereas width $h=32$ expands into multiple orientation and style variants across digits zero through nine alongside a uniform total-ink unit. On Fashion-MNIST, expanding from $h=8$ to $h=16$ shifts from localized collar, sleeve, and hem patches to recognizable full-garment silhouettes before reverting to localized part templates at $h=32$. On SVHN, $h=8$ and $h=16$ allocate positive and negative contrast-paired centered digits accommodating dark-on-light and light-on-dark plaques, whereas $h=32$ tiles the window with localized oriented bars and strokes. On CIFAR-10, contrast-normalized RGB maps exhibit vertical and horizontal color gradients, center-surround blobs, and oriented spatial-frequency gratings.
\item \textbf{Schedule variation, RGB channel structure, and Kronecker expansion (Figure~\ref{fig:gallery_conditions}).} Across independent calls at $h=16$, Astra alternates between holistic class templates (MNIST Single Round~1 and Multi Round~2; Fashion-MNIST Multi Round~1) and localized spatial probes (MNIST Multi Round~1; Fashion-MNIST Single Round~1). In the incomplete single-response CIFAR-10 $h=32$ example (displaying the first $16$ of $32$ units), Astra wrote partial entry lists for five first-layer rows ($192$ to $1{,}092$ of $3{,}072$ entries), omitted the remaining $27$ rows, and proceeded to output all readout rows and \texttt{END}; blank regions reflect zero-filling during decoding rather than an API cutoff. Decomposing RGB channels at $h=16$ shows high inter-channel similarity on SVHN (Red--Green cosine similarity $0.84$--$0.89$, following exact RGB identity at $h=8$), whereas CIFAR-10 units vary channel weights across space (with opposing channel signs at identical pixels in $5$ of $16$ units). Finally, sampling $16$ nonzero filters ($\max|w|>0$) across expanded $1{,}024$-unit Kronecker layers shows rank-one separable stripes at $(1,1)$ giving way at $(16,8)$ on MNIST to recognizable digit templates synthesized as sums of outer products.
\end{itemize}

\clearpage
\end{document}